\documentclass[letterpaper]{article} % DO NOT CHANGE THIS
\usepackage{aaai2027}
\usepackage[hyphens]{url}  % DO NOT CHANGE THIS
\usepackage{graphicx} % DO NOT CHANGE THIS
\usepackage{natbib}  % DO NOT CHANGE THIS AND DO NOT ADD ANY OPTIONS TO IT
\usepackage{caption} % DO NOT CHANGE THIS AND DO NOT ADD ANY OPTIONS TO IT
\usepackage{amsmath}
\usepackage{amssymb}
\usepackage{multirow}

\usepackage{algorithm}
\usepackage[noend]{algorithmic}

\usepackage{newfloat}
\usepackage{listings}
\DeclareCaptionStyle{ruled}{labelfont=normalfont,labelsep=colon,strut=off} % DO NOT CHANGE THIS
\floatstyle{ruled}
\newfloat{listing}{tb}{lst}{}
\floatname{listing}{Listing}

\usepackage{booktabs}

\title{DiscoMol: A Novel Meta-Learning Framework for Discovering Training Rules of Molecular Property Predictors}

\author{
    Zhengjie Nie\textsuperscript{\rm 1}\equalcontrib,
    Xuhan Liu\textsuperscript{\rm 2}\equalcontrib,
    Hui Wang\textsuperscript{\rm 1}\corresponding
}
\affiliations{
    \textsuperscript{\rm 1}Engineering Research Center of Autonomous Unmanned System Technology (Ministry of Education),\\
    School of Artificial Intelligence, Anhui University, Hefei 230601, China\\
    \textsuperscript{\rm 2}XtalPi Inc., Shenzhen Jingtai Technology Co., Ltd., Shenzhen 518100, China
}

\begin{document}

\nocopyright

 \maketitle

\begin{abstract}

Molecular property prediction (MPP) is fundamental to drug discovery but is often constrained by sparse and imbalanced data. Current approaches usually rely on large-scale pre-training, domain-specific models, or large language models, whereas learning effective optimization strategies directly from limited downstream data remains underexplored. Although meta-learning paradigms excel at rapid adaptation under data scarcity, their direct application to MPP often triggers label memorization rather than molecular feature learning. To overcome these limitations, we propose DiscoMol, a meta-learning framework capable of discovering update rules for molecular property predictors. DiscoMol combines traditional molecular features with task-specific graph neural network (GNN) representations to construct a multimodal feature space for base multilayer perceptron learners. Furthermore, it redesigns task formulations, sampling strategies, and feedback mechanisms to transform the MPP task into a bilevel meta-learning problem. Here, the inner loop trains base learners via targets generated by a meta-network based on long short-term memory (LSTM), while the outer loop optimizes this meta-network as the learned update rule for the subsequent fast training of newly initialized predictors. We further replace the learner architecture with GNNs and investigate multi-task meta-training, in which task identifiers and task-balanced sampling allow one shared update rule to learn across multiple molecular property datasets. Experiments on the MoleculeNet benchmark show that DiscoMol achieves competitive performance without large-scale external datasets or massive pre-trained models. These results further indicate that the effectiveness of our framework depends on the learner architecture and task composition, supporting meta-learned optimization as a practical direction for MPP.
\end{abstract}

Code: \url{https://github.com/xtalpi-inc/DiscoMol}.

\section{Introduction}

Molecular property prediction (MPP) is fundamental to AI-driven drug discovery \cite{MPPLR}. Currently, deep learning (DL) architectures, notably graph neural networks (GNNs), have become the dominant techniques for modeling molecular structures. However, the efficacy of most DL paradigms relies on large-scale, high-quality annotated data. In the realm of drug discovery, where experimental datasets are typically scarce and noisy, these methods are highly susceptible to overfitting and poor generalization. Furthermore, purely data-driven neural networks often struggle to explicitly capture macroscopic physicochemical properties, trapping these models in representational bottlenecks.

Recently, meta-learning has demonstrated advantages in addressing data scarcity by enabling rapid task adaptation. For example, frameworks such as DiscoRL \cite{DiscoRL} enable machines to autonomously discover optimization rules by meta-learning from the cumulative training trajectories of base learners across diverse tasks. However, directly applying this paradigm to MPP faces hurdles. Unlike simulated tasks, the complex and strictly finite nature of molecular datasets makes meta-training highly susceptible to memorization overfitting \cite{Memorization}, causing predictions to collapse toward the mean or dominant class. Furthermore, update strategies that only minimize adaptation errors often fail to generalize to structurally distinct test molecules under scaffold splits \cite{Scaffold}.

\begin{figure*}[t]
    \centering
    \includegraphics[width=0.98\textwidth]{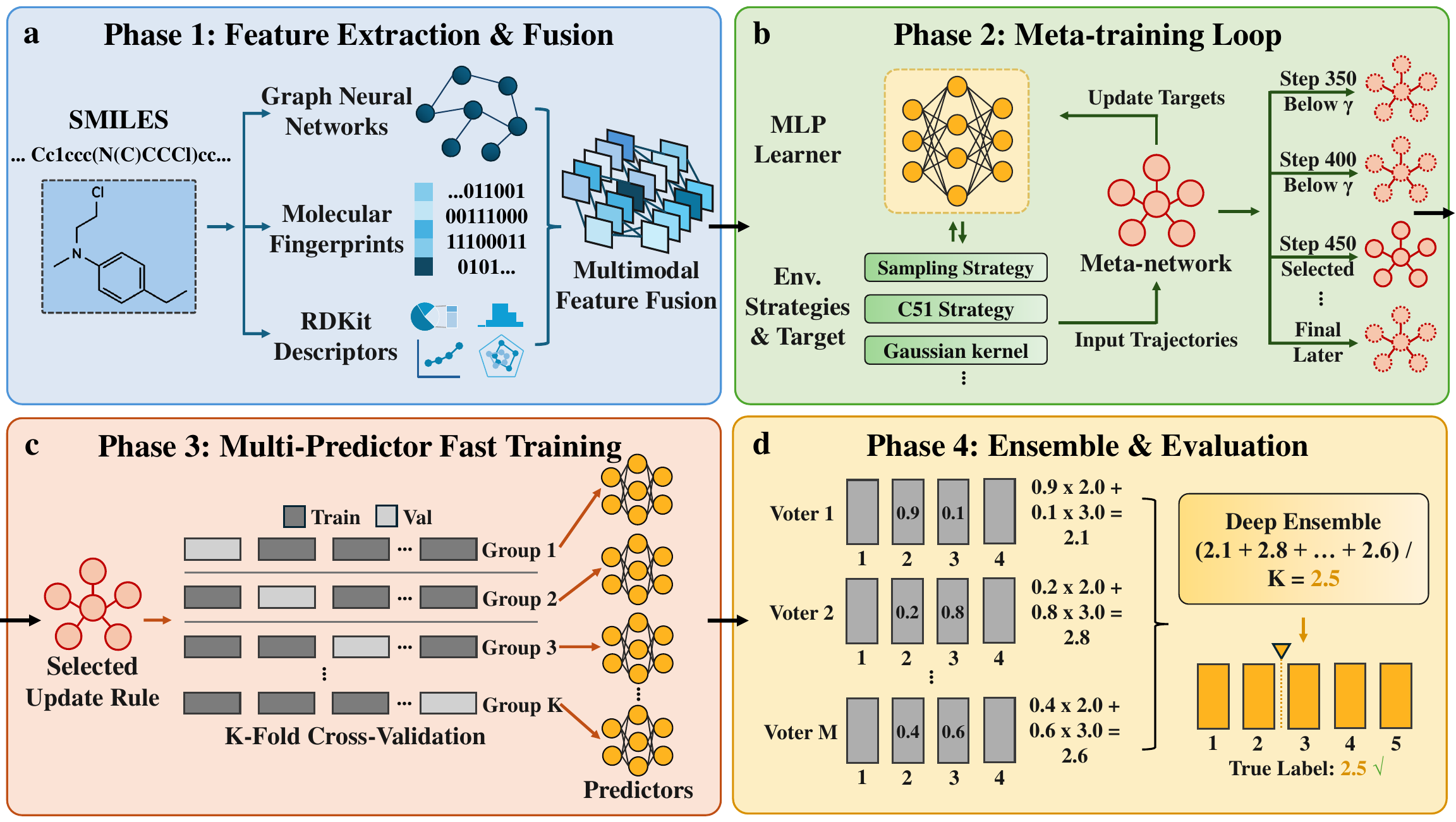}
    \caption{Overview of DiscoMol. (a) Molecular input processing through feature fusion, integrating GNN-extracted representations with traditional fingerprints and RDKit descriptors. (b) The meta-training phase alternates learner updates with meta-network optimization and selects the first checkpoint whose mean meta-training feedback reaches the pre-specified task target \(\gamma\). (c) K-Fold cross-validation splits the dataset to ensure that the training and validation sets are different for each predictor. (d) Deep ensemble will combine their prediction results and improve prediction stability.}
    \label{fig:disco_mol_workflow1}
\end{figure*}

To address these challenges, we propose DiscoMol, a meta-learning framework capable of discovering update rules for molecular property predictors (Fig.~\ref{fig:disco_mol_workflow1}). DiscoMol constructs customized input feature spaces, task formulations, and task-specific feedback mechanisms, enabling the MPP task to be formulated as a meta-learning problem. In the original setting of the multilayer perceptron (MLP) learner \cite{MLP}, DiscoMol fuses traditional molecular descriptors with representations extracted by a task-specific GNN to construct a multimodal feature space \cite{MPPLR}. During bilevel meta-training, a meta-network based on long short-term memory \cite{LSTM} acts as the learned update rule. In the inner loop, it analyzes the evolving predictions and feedback signals of the base learner to generate optimization targets that direct the learner's parameter updates. In the outer loop, meta-gradients \cite{MetaGradient} are propagated through the inner-loop updates of multiple base learners, and their averaged gradients are used to optimize the meta-network parameters. 

After meta-training, the optimized meta-network serves as the discovered update rule and is reused to rapidly train newly initialized predictors within the same MPP setting. To mitigate overfitting in limited-data settings, we incorporate dynamic K-Fold data partitioning \cite{KFold} and ensemble-based prediction \cite{DeepEnsembles} into the rapid training workflow. Moreover, we further extend the framework by replacing the original MLP architecture with graph-based networks, such as GCN and GIN \cite{GNNs,GIN}. This enables the learners, not just its input features, to encode molecular topology during meta-training. We also investigate multi-task meta-training, where a shared update rule interacts with molecules from multiple property datasets. In this setting, task identifiers and task-balanced sampling are introduced to reduce domination by large or highly imbalanced datasets. Our main contributions are summarized as follows:
\begin{itemize}
    \item We reformulate MPP as a meta-learning problem to automatically discover update rules. This enables effective learning directly from limited downstream data, circumventing the reliance on large-scale external datasets or massive pre-trained models.

    \item We introduce a multimodal feature-fusion framework that combines fingerprints, descriptors, and GNN representations, together with dynamic K-Fold partitioning and ensemble-based evaluation to mitigate overfitting and improve robustness under limited data.

    \item We establish a meta-training paradigm for structured graph learners and introduce a multi-task training strategy, analyzing how architecture complexity, task imbalance, and sampling strategies affect meta-training effectiveness and predictive performance.
\end{itemize}

\section{Related Work}

\textbf{Molecular property prediction.} Molecular property prediction (MPP) is a central task in AI-driven drug discovery and materials design \cite{AIDrugDiscovery}. With the development of molecular graph learning, GNNs and message-passing neural networks have become dominant choices by representing atoms and bonds as nodes and edges and learning task-specific molecular representations. Representative graph-based methods, including MPNN \cite{MPNN}, DMPNN \cite{DMPNN}, and AttentiveFP \cite{AttentiveFP}, have achieved strong performance on MPP benchmarks \cite{MoleculeNet}, while pre-trained models such as GROVER \cite{GROVER} exploit large unlabeled molecular corpora to enhance transferable representations \cite{MolCLR, MoleBERT, Chemberta}. However, downstream adaptation still depends on limited task-specific labels and often suffers from poor generalization under scaffold splits \cite{Scaffold}, class imbalance, or noisy experimental labels. 

\textbf{Knowledge-enhanced molecular modeling.} Recent studies further incorporate external chemical knowledge into MPP. Large language models (LLMs) have been used to extract scientific hypotheses, generate molecular rules, or convert natural-language knowledge into executable molecular features. LLM4SD \cite{LLM4SD} is a representative framework that synthesizes literature-derived and data-inferred rules to construct interpretable feature vectors for downstream classifiers. Related works also explore scientific language models and chemistry-oriented LLMs for molecular reasoning and property prediction \cite{Galactica, Chemllm, AutoMolCo, MolEvolve}. Although these methods improve interpretability and inject domain priors, their performance is often tied to the capability of the underlying language model, prompt design, and rule-generation pipeline. Instead of relying on LLMs, an alternative path is to autonomously discover optimization strategies from accumulated training experience.

\textbf{Meta-learning and discovered update rules.} Meta-learning aims to learn learning procedures that can rapidly adapt to new tasks. Prior studies such as learned optimizers, MAML \cite{MAML}, and meta-gradient method \cite{MetaGradient} demonstrate that optimization rules, model initializations, or learning objectives can be improved through meta-level training \cite{MetaLearning, Memorization}. More recently, DiscoRL shows that advanced reinforcement learning algorithms can be automatically discovered from populations of agents and generalized to challenging game environments \cite{DiscoRL}. However, these frameworks are designed primarily for interactive control tasks and do not directly address MPP. DiscoMol bridges this gap by formulating the MPP task as a bilevel meta-learning problem, where a meta-network learns optimization targets from the feedback trajectories of base learners and parameterizes a discovered update rule for adapting newly initialized predictors.

\section{Methodology}
In this section, we detail the implementation of DiscoMol. Following the framework workflow, our discussion includes feature processing, task formulations, optimization target, framework extensions, and evaluation methods.

\subsection{Framework Workflow}

Algorithm~\ref{alg:discomol} summarizes the complete DiscoMol workflow to illustrate the execution of each module.

\begin{algorithm}[tb]
\caption{DiscoMol}
\label{alg:discomol}
\textbf{Input}: Datasets $\mathcal{D}_{tr}$, $\mathcal{D}_{va}$, and $\mathcal{D}_{te}$; learners $M$; inner updates $N$; meta-training steps $T$; downstream training budget $H$; folds $F$; selected ensemble size $K$ ; feedback target \(\gamma_{\mathcal D}\)\par
\textbf{Parameter}: Update rule parameters $\eta$ \par
{\small
\textbf{Output}: Discovered update rule $\eta^{*}$ and ensemble predictions
$\bar{\mathbf{p}}_{\mathrm{te}}$\par
}
\begin{algorithmic}[1]
\STATE $(\mathbf{X}_{tr},\mathbf{X}_{va},\mathbf{X}_{te})
\leftarrow \textsc{BuildFeatures}
(\mathcal{D}_{tr},\mathcal{D}_{va},\mathcal{D}_{te})$
\STATE $\mathcal{E}_{meta}
\leftarrow \textsc{BuildEnvironment}(\mathbf{X}_{tr},\mathbf{y}_{tr})$

\STATE Initialize $\eta$, $\{(w_m,c_m)\}_{m=1}^{M}$

\FOR{$t=1$ to $T$}
    \FOR{$m=1$ to $M$}
        \STATE $(w_m^{(0)},c_m^{(0)})
        \leftarrow(w_m,c_m)$

        \FOR{$n=1$ to $N$}
            \STATE $(\tau_{m,n}^{in},c_m^{(n)})
            \leftarrow
            \textsc{Rollout}
            (\mathcal E_{\mathrm{meta}},
            w_m^{(0)},c_m^{(n-1)})$

            \STATE $w_m^{(n)}
            \leftarrow
            \textsc{LearnerStep}
            (w_m^{(n-1)},\tau_{m,n}^{in};\eta)$
        \ENDFOR

        \STATE $(\tau_m^{out},c_m^{out})
        \leftarrow
        \textsc{Rollout}
        (\mathcal E_{\mathrm{meta}},w_m^{(0)},c_m^{(N)})$

        \STATE $\mathcal L_m^{meta}
        \leftarrow
        \textsc{MetaLoss}
        (w_m^{(N)},\tau_m^{out})$

        \STATE $g_m
        \leftarrow\nabla_{\eta}\mathcal L_m^{meta}$

        \STATE $(w_m,c_m)
        \leftarrow(w_m^{(N)},c_m^{out})$
    \ENDFOR

    \STATE $\eta\leftarrow
    \textsc{MetaStep}
    \left(\eta,\frac{1}{M}\sum_{m=1}^{M}g_m\right)$

    \STATE $\eta^{*}\leftarrow
    \textsc{SelectRule}
    \left(\eta,s_t,\gamma_{\mathcal D}\right)$
\ENDFOR

\STATE $\mathcal{S}\leftarrow
\mathcal{D}_{\mathrm{tr}}\cup\mathcal{D}_{\mathrm{va}}$
\FOR{$f=1$ to $F$}
    \STATE $(\mathcal{S}_{f}^{\mathrm{tr}},
    \mathcal{S}_{f}^{\mathrm{va}})
    \leftarrow
    \textsc{StratifiedSplit}(\mathcal{S},f)$
    
    \STATE $(w_f^{*},v_f)\leftarrow
    \textsc{TrainPredictor}
    (\eta^{*},\mathcal{S}_{f}^{\mathrm{tr}},
    \mathcal{S}_{f}^{\mathrm{va}},H)$
    
    \STATE $\mathbf{p}_{f}\leftarrow
    \textsc{Predict}(w_f^{*},\mathcal{D}_{\mathrm{te}})$
\ENDFOR
\STATE $\mathcal{I}\leftarrow
\textsc{TopK}(\{v_f\}_{f=1}^{F},K)$
\STATE $\bar{\mathbf{p}}_{\mathrm{te}}\leftarrow
\frac{1}{K}\sum_{f\in\mathcal{I}}\mathbf{p}_{f}$
\STATE \textbf{return} $\eta^{*},\bar{\mathbf{p}}_{\mathrm{te}}$
\end{algorithmic}
\end{algorithm}

\begin{figure*}[t]
    \centering
    \includegraphics[width=0.98\textwidth]{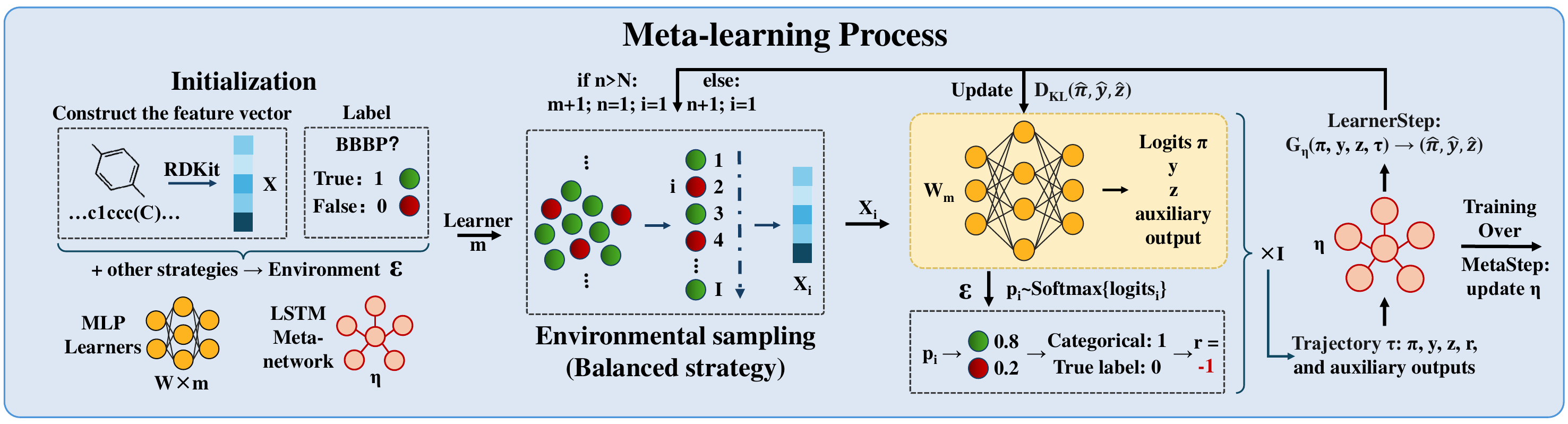}
    \caption{Meta-learning Process. Initialization: Initialize the environment, meta-network, and learners; Learner Update: The learner receives feature vectors sampled by the environment to generate predictions and auxiliary outputs, which the environment uses to compute feedback; Meta-Update: The meta-network is updated by computing the average meta-loss across all learners.}
    \label{fig:metalearningprocess}
\end{figure*}

\subsubsection{Multimodal Feature Fusion}

Following scaffold splitting, the molecular data are divided into training, validation, and test sets. A task-specific GNN is trained on the training set and the graph-level feature vectors before its prediction head are extracted. \textsc{BuildFeatures} performs early feature fusion by concatenating these vectors \cite{MPPLR} with molecular fingerprints and physicochemical descriptors \cite{Morgan, MDL, RDKit}. The same operations are then applied to the validation and test sets. The validation features are used for rule selection and subsequent K-Fold training, whereas the test features are used only for final evaluation.

\subsubsection{Molecular Task Formulation}

\textsc{BuildEnvironment} uses the fused training features $\mathbf{X}_{tr}$ and labels $\mathbf{y}_{tr}$ to construct the meta-training environment $\mathcal{E}_{meta}$, which specifies the sampling strategy, prediction targets, and the feedback function for each type of task. At each step, $\mathcal{E}_{meta}$ samples a molecule, provides its feature vector to a base learner (MLP), and computes feedback from the resulting prediction and label (Fig.~\ref{fig:metalearningprocess}). For classification, the learner outputs class probabilities, and the feedback reflects whether the predicted class matches the corresponding label. For regression, inspired by the distributional formulation of C51 \cite{C51}, continuous training labels are partitioned into $B$ ordered bins, and the learner predicts a probability distribution over these bins; the continuous estimate is subsequently recovered from the predicted probabilities and bin centers. The feedback further reflects the distance between the predicted and target bins. 

\subsubsection{Bilevel Meta-training}

The objective of meta-training is to learn a target generator that guides learner optimization based on prediction and feedback experience. DiscoMol maintains a meta-network parameterized by $\eta$, $M$ learners with parameters $\{w_m\}_{m=1}^{M}$, and their interaction states $\{c_m\}_{m=1}^{M}$. An empty collection $\mathcal{C}$ is initialized to store candidate update rules. At each meta-training step, $(w_m^{(0)},c_m^{(0)})$ records the current parameters and interaction state of learner $m$ before the inner loop. For learner $m$, at each inner step $n$, \textsc{Rollout} uses $w_m^{(0)}$ and $c_m^{(n-1)}$ to collect an inner trajectory $\tau_{m,n}^{in}$ and advances the interaction state to $c_m^{(n)}$. Each trajectory contains sampled molecular observations, prediction decisions, scalar feedback, and the auxiliary outputs generated during collection. Although $w_m^{(0)}$ is used for all inner rollouts, the advancing interaction state provides different molecular samples at successive inner steps. 

Within \textsc{LearnerStep}, the current learner $w_m^{(n-1)}$ performs forward inference on the observations in $\tau_{m,n}^{in}$ to obtain the predictive distribution $\pi$ and the auxiliary outputs $y$ and $z$. Following
DiscoRL \cite{DiscoRL}, the meta-network $G_{\eta}$ maps these outputs, together with relevant quantities
from the training environment, to the corresponding targets:
\begin{equation}
(\hat{\pi},\hat{y},\hat{z})
=
G_{\eta}\left(\pi,y,z;\tau_{m,n}^{in}\right).
\end{equation}
The learner is updated by minimizing the distances between its outputs and the generated targets:
\begin{equation}
\mathcal{L}_{m,n}^{target}=D_{\mathrm{KL}}(\hat{\pi}\Vert\pi)+D_{\mathrm{KL}}(\hat{y}\Vert y)+D_{\mathrm{KL}}(\hat{z}\Vert z_a),
\end{equation}
where $\mathrm{KL}$ denotes the Kullback--Leibler divergence, and $z_a$ denotes the component of $z$ associated with the recorded prediction decision. During the inner loop, \(\eta\) remains fixed, and \textsc{LearnerStep} uses the generated targets to construct the complete learner objective and update \(w_m^{(n-1)}\) to \(w_m^{(n)}\). An overview of the internal meta-learning process is illustrated in Fig.~\ref{fig:metalearningprocess}. The complete learner loss, including its auxiliary terms, is provided in Appendix A.

After the inner updates, an outer trajectory $\tau_m^{out}$ is collected from the interaction state $c_m^{(N)}$ using $w_m^{(0)}$. The updated learner $w_m^{(N)}$ then performs forward inference on its stored observations. In $\textsc{MetaLoss}(w_m^{(N)},\tau_m^{out})$, $w_m^{(N)}$ determines the resulting predictive outputs, whereas $\tau_m^{out}$ provides the recorded decisions and feedback. These quantities, together with the corresponding advantage estimates, are used to compute the meta-objective $\mathcal{L}_m^{meta}$. Differentiating this objective with respect to $\eta$ gives $g_m$, the gradient contributed by learner $m$ to the meta-network update. \textsc{MetaStep} averages the gradients from all learners and updates $\eta$. The rule is selected when the mean feedback \(s_t\) first reaches the pre-specified task target \(\gamma_{\mathcal D}\). See Appendix A for details.

\subsubsection{K-Fold Training and Ensemble Evaluation}
After meta-training, the selected update rule $\eta^{*}$ is used to train multiple newly initialized predictors. The original training and validation sets are first combined into the support set $\mathcal{S}$, while the test set remains held out. For each of the $F$ folds, \textsc{StratifiedSplit} partitions $\mathcal{S}$ into the fold training set $\mathcal{S}_{f}^{\mathrm{tr}}$ and fold validation set $\mathcal{S}_{f}^{\mathrm{va}}$ while preserving the class distribution.

\textsc{TrainPredictor} initializes a new MLP predictor and trains it on $\mathcal{S}_{f}^{\mathrm{tr}}$ using the fixed rule $\eta^{*}$ for a maximum of $H$ steps. The predictor is periodically evaluated on $\mathcal{S}_{f}^{\mathrm{va}}$, and the parameters $w_f^{*}$ with the highest validation ROC-AUC $v_f$ are retained. \textsc{Predict} then uses $w_f^{*}$ to produce the test probability vector $\mathbf{p}_f$. After all folds are completed, \textsc{TopK} returns the index set $\mathcal{I}$ of the $K$ predictors with the highest validation scores. Their probability vectors are averaged to obtain the final prediction $\bar{\mathbf{p}}_{\mathrm{te}}$.

\begin{figure*}[t]
    \centering
    \includegraphics[width=0.98\textwidth]{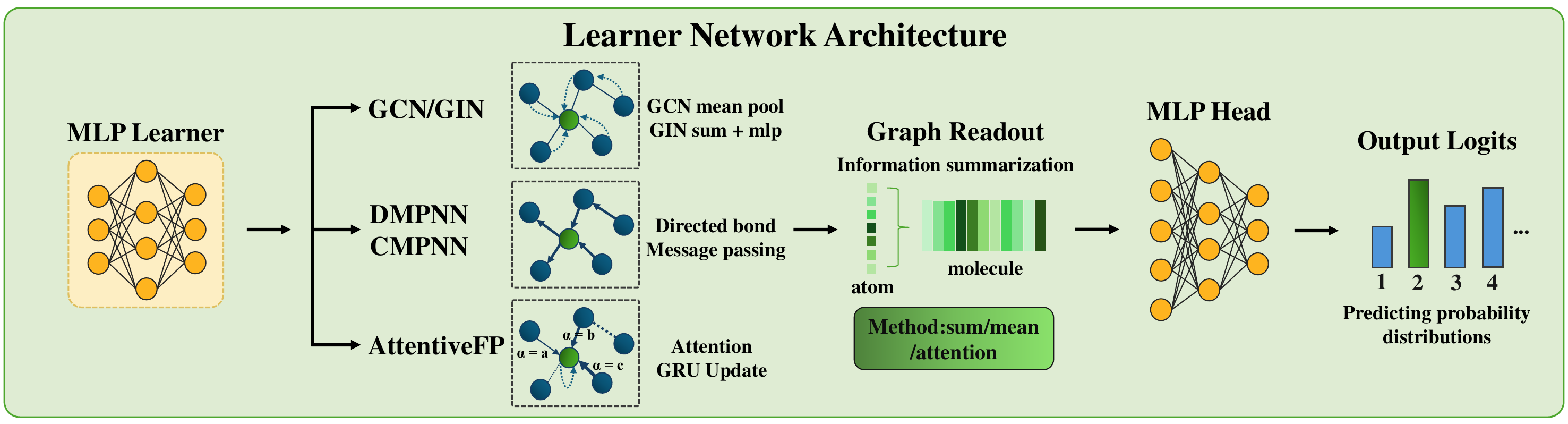}
    \caption{Structured graph learners: the graph encoder replaces the MLP torso of the original architecture.}
    \label{fig:graph_native2}
\end{figure*}

\subsubsection{Feedback Function Design}

At each training step, the feedback function maps the prediction and its corresponding label to a scalar signal $r_t$. This signal reflects prediction quality and is recorded in the trajectory for the meta-network. For classification, the feedback is $+1$ when the predicted class matches the true class and $-1$ otherwise.

For regression, the standardized training labels are partitioned into $B$ ordered bins with centers $\{c_b\}_{b=0}^{B-1}$, and the prediction $a_t$ identifies one of these bins. Inspired by the Gaussian kernel \cite{Kernels}, the feedback is defined as:
\begin{equation}
\begin{aligned}
\bar{a}_t
    &= \operatorname{clip}(a_t,0,B-1),\\
r_t
    &=2\exp\left[
        -\frac{1}{2}
        \left(
        \frac{c_{\bar{a}_t}-y_t}{\sigma}
        \right)^2
       \right]-1,
\end{aligned}
\end{equation}
where $y_t$ is the standardized continuous label and $\sigma$ controls the tolerance to prediction error. The feedback approaches $+1$ when the selected bin center is close to the target and decreases smoothly toward $-1$ as their distance increases.

\subsection{Structured Graph Learners and Multi-Task}

With well-designed environment, DiscoMol can train various GNNs tailored for MPP and achieve better performance than conventional training methods. In addition, DiscoMol supports multi-task training, aiming to train learner networks that can handle multiple prediction tasks simultaneously and further improve the general applicability of the model.

\subsubsection{Learner Network}
The learners participating in meta-training can be of other types of neural network architectures. To enable the policy network to capture the structural dependencies of the underlying molecular topology, we restructured the original learner architecture (MLP) and proposed a structured molecular graph learner design. We instantiate this graph learner interface with several commonly used molecular architectures, including GCN, GIN, DMPNN, CMPNN \cite{CMPNN}, and AttentiveFP. These models differ in how they aggregate atomic and bond-level information, but they share the same interaction protocol with the environment and the same update interface. This makes it possible to study whether discovered update rules can serve as a general training mechanism for GNNs under limited-data settings. The process is as follows:

\begin{itemize}
    \item Each molecule is represented as a padded molecular graph consisting of atom features, an adjacency matrix, a node mask, and, when required, bond features. 
    \item The graph encoder replaces the MLP torso of the original learner. After message passing and graph-level pooling, the resulting molecular embedding is passed to the same policy and auxiliary heads used in DiscoMol, producing output logits required by the meta-network (Fig.~\ref{fig:graph_native2}).
\end{itemize}

\subsubsection{Multi-task Training}

For multi-task training, we append a one-hot task identifier to each graph observation and use task-aware conditioning in the graph encoder, enabling a single learner to distinguish the property being predicted while interacting with molecules from multiple datasets. The environment first samples a task and then balances positive and negative examples within that task, preventing large or highly imbalanced datasets from dominating training. All tasks are optimized with the same discovered update rule, allowing us to evaluate whether a single update rule can support multiple molecular prediction tasks.

\begin{table*}[t]
\centering
{%
\small
\setlength{\tabcolsep}{2pt}
\begin{tabular*}{\textwidth}{@{\extracolsep{\fill}}llccccccc@{}}
\toprule
\multirow{2}{*}{\textbf{Category}} &
\multirow{2}{*}{\textbf{Method}} &
\multicolumn{4}{c}{\textbf{Classification (ROC-AUC $\uparrow$)}} &
\multicolumn{3}{c}{\textbf{Regression (RMSE $\downarrow$)}} \\
\cmidrule(lr){3-6}
\cmidrule(lr){7-9}
& & BBBP & BACE & ClinTox & HIV & FreeSolv & ESOL & Lipo \\
\midrule

\multirow{6}{*}{\begin{tabular}[c]{@{}l@{}}Pre-trained \\ models\end{tabular}}
& AttrMask \cite{AttrMask}
& 65.6$\pm$1.4 & 77.9$\pm$1.8 & 74.1$\pm$4.3 & 75.5$\pm$1.4
& 2.88$\pm$0.02 & 1.10$\pm$0.05 & 0.72$\pm$0.01 \\

& GraphCL \cite{GraphCL}
& 69.5$\pm$2.4 & 74.5$\pm$2.1 & 77.5$\pm$3.7 & 75.0$\pm$0.7
& 3.58$\pm$0.31 & 1.25$\pm$0.07 & 0.75$\pm$0.02 \\

& GraphMVP \cite{GraphMVP}
& 70.9$\pm$0.5 & 79.3$\pm$1.5 & 79.5$\pm$2.8 & 75.8$\pm$0.5
& 2.90$\pm$0.19 & 1.07$\pm$0.02 & 0.69$\pm$0.01 \\

& 3DInfomax \cite{3DInfomax}
& 69.3$\pm$1.2 & 78.8$\pm$1.9 & 63.0$\pm$3.3 & 75.8$\pm$1.2
& 2.78$\pm$0.11 & 0.88$\pm$0.04 & 0.69$\pm$0.02 \\

& MoleBERT \cite{MoleBERT}
& 71.9$\pm$1.6 & 80.9$\pm$1.4 & 78.5$\pm$3.0 & 78.0$\pm$0.8
& 3.05$\pm$0.04 & 1.00$\pm$0.03
& 0.68$\pm$0.02 \\

& MolCLR \cite{MolCLR}
& 73.6$\pm$1.6 & 81.5$\pm$1.6
& \underline{91.8$\pm$2.6} & 77.2$\pm$1.3
& 2.70$\pm$0.07 & 1.25$\pm$0.02 & 0.70$\pm$0.02 \\
\midrule

\multirow{3}{*}{LLM-based}
& AutoMolCo \cite{AutoMolCo}
& 65.3$\pm$1.2 & 70.7$\pm$1.6 & \textemdash & \textemdash
& \textbf{2.07$\pm$0.13} & 0.84$\pm$0.02 & \textemdash \\

& MolEvolve \cite{MolEvolve}
& 72.9$\pm$1.5 & 78.8$\pm$1.2 & 76.8$\pm$1.7 & \textemdash
& \textemdash & 0.69$\pm$0.03 & 0.82$\pm$0.01 \\

& LLM4SD \cite{LLM4SD}
& \underline{75.8$\pm$0.5}
& \underline{83.8$\pm$0.6}
& 90.9$\pm$3.3
& \textbf{78.9$\pm$0.7}
& 2.60$\pm$0.02
& \textbf{0.52$\pm$0.04}
& 0.68$\pm$0.01 \\
\midrule

\multirow{3}{*}{DiscoMol (Ours)}
& DiscoMol-MLP
& 72.3$\pm$1.0 & 82.5$\pm$1.0 & 80.7$\pm$1.4 & 77.8$\pm$0.5
& 3.22$\pm$0.38 & 1.25$\pm$0.13 & 0.86$\pm$0.06 \\

& DiscoMol-GIN
& 70.3$\pm$1.6 & 78.7$\pm$1.3 & 79.6$\pm$0.9 & 77.0$\pm$0.5
& 2.63$\pm$0.05 & 0.62$\pm$0.05 & \underline{0.62$\pm$0.01} \\

& DiscoMol-FTP
& \textbf{76.5$\pm$1.4}
& \textbf{84.3$\pm$1.3}
& \textbf{92.2$\pm$1.4}
& \textbf{78.9$\pm$1.0}
& \underline{2.21$\pm$0.24}
& \underline{0.61$\pm$0.03}
& \textbf{0.56$\pm$0.01} \\
\bottomrule
\end{tabular*}
}
\caption{Comprehensive performance comparison on MPP benchmarks. Classification performance is reported in ROC-AUC (\%) where higher is better, and regression performance is measured by RMSE where lower is better. The best results, along with comparable top performances, are highlighted in bold, and the second-best results are underlined.}
\label{tab:comprehensive_results_main}
\end{table*}

\section{Experiments}

\subsection{Datasets and Experimental Setup}

All experimental datasets are sourced from the MoleculeNet benchmark curated by the Pande Group at Stanford University \cite{MoleculeNet}. To ensure a fair performance comparison, we adopt presplit datasets (scaffold splits) from LLM4SD \cite{LLM4SD}. These tasks include four classification tasks (BBBP, BACE, ClinTox, and HIV) and three physical chemistry regression tasks (ESOL, FreeSolv, and Lipophilicity). In accordance with standard testing protocols, we execute a single pass over the entire test set to compute the ROC-AUC and RMSE metrics for classification and regression tasks, respectively. Please refer to Appendix B for more details.

\subsection{Overall Performance}

To evaluate the predictive efficacy of DiscoMol, we conducted a comprehensive comparative analysis against various baseline models, including traditional GNN-based pre-trained methods and recent LLM-based frameworks. The empirical results across multiple MoleculeNet benchmark datasets are summarized in Tab.~\ref{tab:comprehensive_results_main}. The mean and standard deviation of the test performance on each benchmark are reported, obtained via 5 independent runs. For fair comparison, all methods follow identical data splits and test protocol.

DiscoMol-GIN/MLP report the performance of learners adopting GIN and MLP architectures, respectively, which are continuously trained by the update rule during meta-training. DiscoMol-FTP (Fast Training Predictor) denotes the prediction results of new predictors (MLP) rapidly trained using the discovered update rule. In the classification tasks, the proposed DiscoMol-FTP achieves the best ROC-AUC on BBBP (76.5\%), BACE (84.3\%), and ClinTox (92.2\%), while tying for the best performance on HIV (78.9\%). For the regression tasks, the DiscoMol framework maintains highly competitive performance. The DiscoMol-FTP achieves the lowest RMSE (0.56) on Lipophilicity and the second-lowest on FreeSolv (2.21) and ESOL (0.61), demonstrating the value of learned update rules for continuous physicochemical properties. While large-scale pre-training, domain-specific models, and LLMs demand massive datasets and range from days on a single GPU to months on thousands of A100s, DiscoMol circumvents large-scale pre-training, executing meta-training to final inference in 5–25 minutes per task on a single RTX 5090 (see Appendix B for the cost comparison).

\begin{figure}[t]
    \centering
    \includegraphics[width=\linewidth]{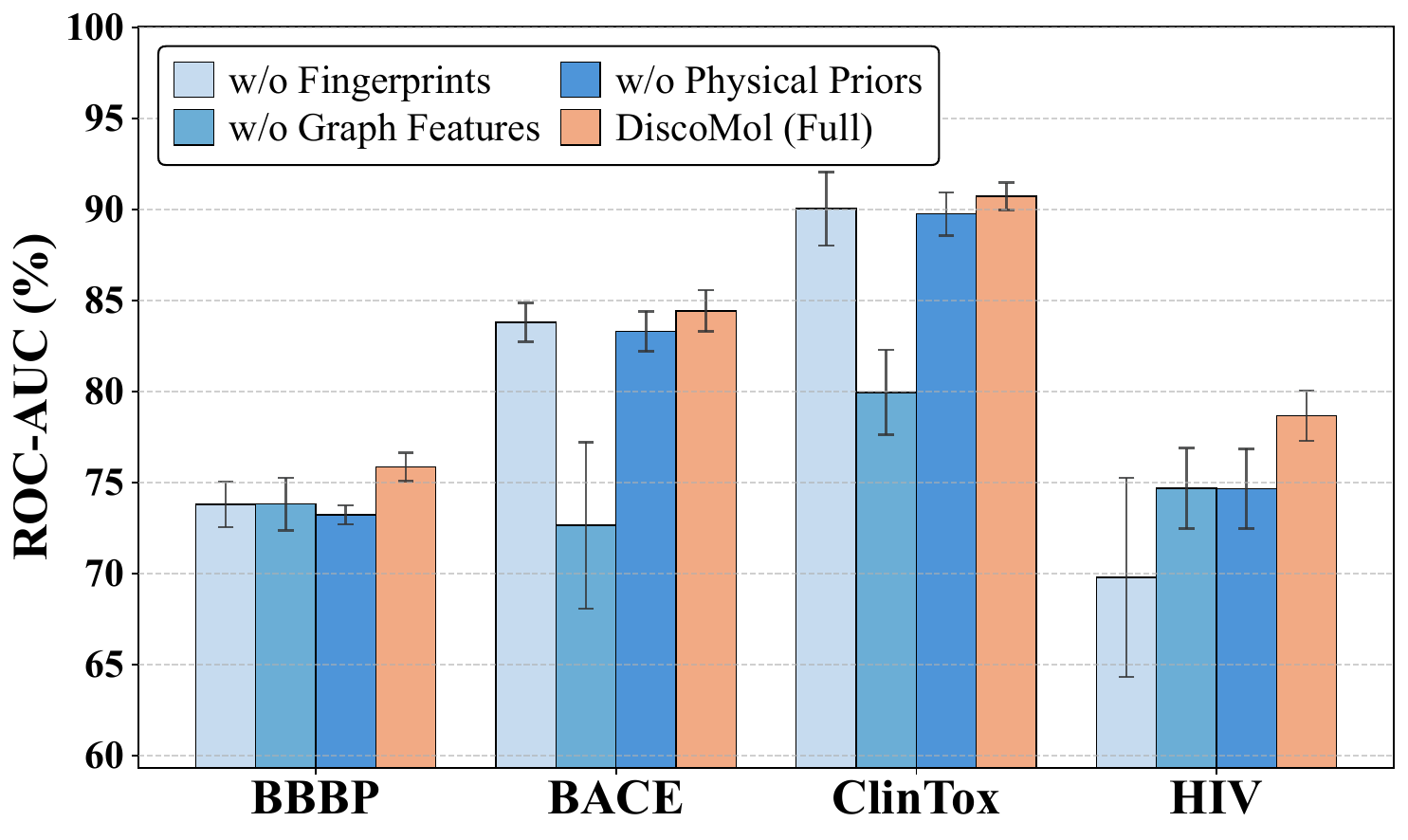} 
    \caption{Feature-fusion ablation results. Removing molecular fingerprints or graph features produces the largest performance degradation, whereas combining graph representations, fingerprints, and physicochemical descriptors provides the strongest overall performance.}
    \label{fig:feature_fusion_experiments}
\end{figure}

\begin{table}[t]
\centering
{%
\small
\setlength{\tabcolsep}{3pt}
\renewcommand{\arraystretch}{0.96}
\begin{tabular}{@{}lcccc@{}}
\toprule
\textbf{Update mechanism}
& BBBP & BACE & ClinTox & HIV \\
\midrule
CE + Matched Adam
& \underline{76.3$\pm$1.7}
& \underline{83.6$\pm$1.1}
& 91.5$\pm$1.3
& 77.7$\pm$0.6 \\

CE + AdamW
& 76.2$\pm$1.7
& \underline{83.6$\pm$1.1}
& \underline{91.6$\pm$1.3}
& 77.8$\pm$0.5 \\

CE + SGD-M
& 76.1$\pm$1.4
& 83.5$\pm$0.5
& \underline{91.6$\pm$1.0}
& \underline{78.2$\pm$1.1} \\

DiscoMol rule
& \textbf{76.5$\pm$1.4}
& \textbf{84.3$\pm$1.3}
& \textbf{92.2$\pm$1.4}
& \textbf{78.9$\pm$1.0} \\
\bottomrule
\end{tabular}
}
\caption{Matched comparison of learner update mechanisms. All methods follow the same experimental protocol and differ only in the learner update mechanism. The conventional baselines replace the meta-learned rule with cross-entropy training and the indicated optimizer.}
\label{tab:matched_optimizers}
\end{table}

\subsection{Feature Fusion Experiments}

To systematically validate the necessity of multimodal feature fusion, we conducted ablation studies focusing on the data loading and feature extraction modules. Since the state observation vector supports dynamic decoupling, we isolated and assessed the contributions of individual modalities (Fig.~\ref{fig:feature_fusion_experiments}). Specifically, we configured three restricted variants: one excluding molecular fingerprints (fusing solely GNN representations and RDKit descriptors), one excluding graph features (using fingerprints and RDKit descriptors), and one excluding physical priors (combining GNN features and fingerprints). These are compared against the full multimodal feature fusion of DiscoMol, which integrates all three components to demonstrate the orthogonal complementarity among these distinct perspectives. 

\begin{figure*}[t]
    \centering
    \includegraphics[width=1\textwidth]{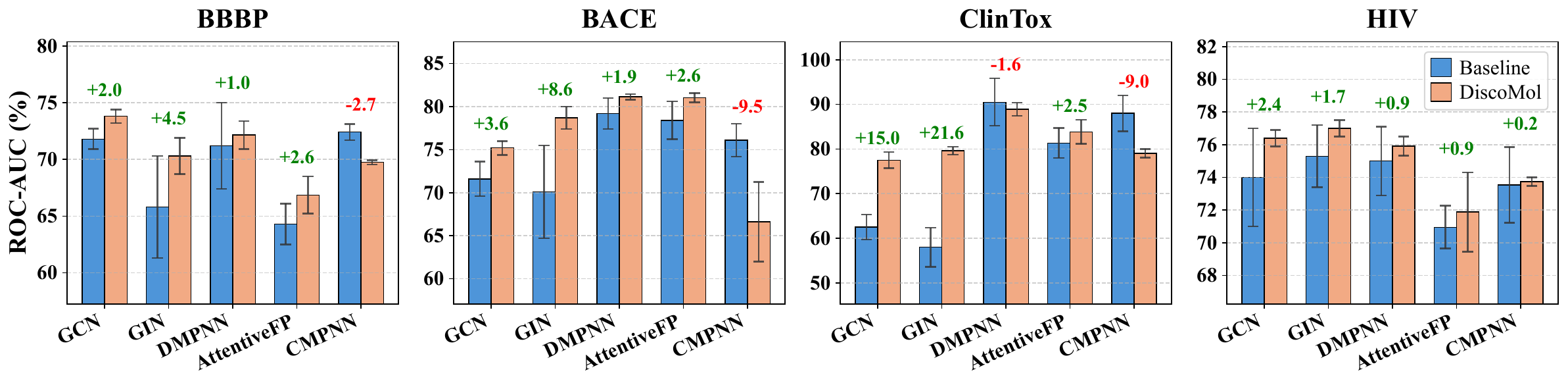}
    \caption{Single-task results of graph learners on molecular classification benchmarks. For each architecture, the supervised baseline is compared with the corresponding DiscoMol-trained learner. For example, on BACE, the GIN learner improves from 70.1\% (ROC-AUC) under supervised training to 78.7\% after DiscoMol meta-training.}
    \label{fig:single_task_graph_learners}
\end{figure*}

\subsubsection{Isolating the Learned Update Mechanism}

Because \(G_\eta\) generates learner targets rather than directly applying a conventional parameter-space transformation, we refer to it as a meta-learned update mechanism. To isolate its contribution, We constructed three fully matched baselines in which the generated targets and rule-guided learner objective were replaced by standard cross-entropy training with Matched Adam, AdamW, or SGD with momentum. All other components, including fused features, learner architecture, data splits, random seeds, sampling, K-Fold protocol, and ensemble aggregation, were kept identical. 

As shown in Table~\ref{tab:matched_optimizers}, DiscoMol achieved the highest mean ROC-AUC on all four classification benchmarks. The gains over the strongest matched optimizer on each task were modest (0.2--0.7 percentage points) but consistently positive. Compared with the mean performance of the three matched optimizer controls, DiscoMol improved ROC-AUC by 0.3, 0.7, 0.6, and 1.0 percentage points on BBBP, BACE, ClinTox, and HIV, respectively. Their consistent direction indicates that the learned update mechanism contributes additional predictive value beyond the shared feature, sampling, and ensemble pipeline.

\subsection{Graph Learner Experiments}

We further evaluate whether DiscoMol can be used to train molecular graph learners directly. In this setting, the original MLP learner is replaced by GNNs, including GCN, GIN, DMPNN, AttentiveFP, and CMPNN. For each architecture, we compare the conventional supervised baseline with its DiscoMol-trained counterpart on the same MPP tasks. Our results suggest that DiscoMol is particularly effective for relatively compact graph learners (Fig.~\ref{fig:single_task_graph_learners}). GCN and GIN achieve consistent improvements across all four benchmarks in the single-task setting. For more complex architectures, the gains are more task-dependent: DMPNN improves on certain datasets, while CMPNN shows unstable behavior under the current memory configuration. This indicates that increasing the learner capacity does not automatically improve performance; instead, the effectiveness of meta-learning depends on the interaction between architecture complexity, sampling strategy, and feedback design.

\subsection{Multi-task Training Experiments}

We also study whether one graph learner can be meta-trained across multiple molecular classification datasets. In this setting, the environment merges BBBP, BACE, ClinTox, and HIV, appends a task identifier to each graph observation, and applies task-class-balanced sampling. This prevents the training trajectory from being dominated by large or highly imbalanced datasets. We compare the multi-task learner with both the conventional baseline and the single-task DiscoMol learner. The preliminary results show that multi-task training can transfer useful learning signals across datasets (Tab.~\ref{tab:multi_task_graph_learners}), especially for BACE and ClinTox. For GCN, multi-task training preserves the BBBP baseline level while improving BACE, ClinTox, and HIV over conventional training. For GIN, the multi-task setting improves BACE and ClinTox substantially, but suffers from task interference on BBBP and HIV compared with single-task DiscoMol training.

\begin{table}[t]
\centering
{%
\small
\setlength{\tabcolsep}{1mm}
\renewcommand{\arraystretch}{0.90}
\setlength{\aboverulesep}{0.25ex}
\setlength{\belowrulesep}{0.35ex}

\begin{tabular*}{\columnwidth}
{@{\extracolsep{\fill}}lcccc@{}}
\toprule
& \multicolumn{4}{c}{\textbf{ROC-AUC ($\uparrow$)}} \\
\cmidrule(lr){2-5}
\textbf{Training} & BBBP & BACE & ClinTox & HIV \\
\midrule

\multicolumn{5}{@{}l}{\footnotesize\textbf{GCN}} \\[-1.5pt]
Supervised
& 71.8$\pm$0.9
& 71.6$\pm$2.0
& 62.5$\pm$2.8
& 74.0$\pm$3.0 \\
DiscoMol-ST
& \textbf{73.8$\pm$0.6}
& 75.2$\pm$0.8
& 77.5$\pm$1.8
& \textbf{76.4$\pm$0.5} \\
DiscoMol-MT
& 70.9$\pm$1.2
& \textbf{78.7$\pm$0.9}
& \textbf{82.0$\pm$4.2}
& \textbf{76.5$\pm$1.4} \\

\midrule
\multicolumn{5}{@{}l}{\footnotesize\textbf{GIN}} \\[-1.5pt]
Supervised
& 65.8$\pm$4.5
& 70.1$\pm$5.4
& 58.0$\pm$4.4
& 75.3$\pm$1.9 \\
DiscoMol-ST
& \textbf{70.3$\pm$1.6}
& 78.7$\pm$1.3
& 79.6$\pm$0.9
& \textbf{77.0$\pm$0.5} \\
DiscoMol-MT
& 67.8$\pm$1.4
& \textbf{80.3$\pm$1.4}
& \textbf{89.6$\pm$1.0}
& 74.0$\pm$0.1 \\
\bottomrule
\end{tabular*}
}
\caption{Preliminary multi-task graph-learner results. ST and MT denote single-task and multi-task training, respectively. Multi-task learners are trained jointly on BBBP, BACE, ClinTox, and HIV using task-conditioned graph observations and task-class-balanced sampling.}
\label{tab:multi_task_graph_learners}
\end{table}

\subsection{Further Experiments}

We provide additional experiments and analyses in Appendices B and C, including balanced-sampling ablations, evaluations of K-Fold and ensemble strategies, and analyses of molecular representations, feature importance, and data imbalance. We further examine whether the discovered update rule transfers across tasks. In each transfer setting the rule is learned on a source task and frozen before being applied to newly initialized predictors on the other tasks. The transferred rules stay close to the corresponding within-task references on both the classification and the regression tasks in most settings. Further experimental analysis is provided in Appendix C.

\section{Conclusion And Future Work}

In this paper, we present DiscoMol, a meta-learning framework tailored for molecular property prediction (MPP). Our primary contribution lies in providing a new training paradigm that automatically discovers optimization rules, enabling predictors to fully exploit the information within strictly limited datasets. Extensive evaluations on the MoleculeNet benchmark demonstrate that DiscoMol effectively mitigates the high-variance limitations inherent to singular models in data-scarce tasks. Looking ahead, future work will primarily focus on exploring "universal meta-rules" capable of cross-domain generalization. Furthermore, as a modular framework, we intend to extend DiscoMol beyond MPP to advanced drug discovery applications, specifically retrosynthetic analysis and de novo molecular design.

\bibliography{aaai2027}

@article{DiscoRL,
  title={Discovering state-of-the-art reinforcement learning algorithms},
  author={Oh, Junhyuk and Farquhar, Gregory and Kemaev, Iurii and Calian, Dan A and Hessel, Matteo and Zintgraf, Luisa and Singh, Satinder and Van Hasselt, Hado and Silver, David},
  journal={Nature},
  volume={648},
  number={8093},
  pages={312--319},
  year={2025},
  publisher={Nature Publishing Group UK London}
}

@article{LLM4SD,
  title={Large language models for scientific discovery in molecular property prediction},
  author={Zheng, Yizhen and Koh, Huan Yee and Ju, Jiaxin and Nguyen, Anh TN and May, Lauren T and Webb, Geoffrey I and Pan, Shirui},
  journal={Nature Machine Intelligence},
  volume={7},
  number={3},
  pages={437--447},
  year={2025},
  publisher={Nature Publishing Group UK London}
}

@inproceedings{C51,
  title={A distributional perspective on reinforcement learning},
  author={Bellemare, Marc G and Dabney, Will and Munos, R{\'e}mi},
  booktitle={International conference on machine learning},
  pages={449--458},
  year={2017},
  publisher={PMLR}
}

@article{DeepEnsembles,
  title={Simple and scalable predictive uncertainty estimation using deep ensembles},
  author={Lakshminarayanan, Balaji and Pritzel, Alexander and Blundell, Charles},
  journal={Advances in neural information processing systems},
  volume={30},
  year={2017}
}

@article{MPPLR,
  title={Advancements in molecular property prediction: A survey of single and multimodal approaches: T. Liyaqat et al.},
  author={Liyaqat, Tanya and Ahmad, Tanvir and Saxena, Chandni},
  journal={Archives of Computational Methods in Engineering},
  volume={33},
  number={1},
  pages={613--643},
  year={2026},
  publisher={Springer}
}

@article{MoleculeNet,
  title={MoleculeNet: a benchmark for molecular machine learning},
  author={Wu, Zhenqin and Ramsundar, Bharath and Feinberg, Evan N and Gomes, Joseph and Geniesse, Caleb and Pappu, Aneesh S and Leswing, Karl and Pande, Vijay},
  journal={Chemical science},
  volume={9},
  number={2},
  pages={513--530},
  year={2018},
  publisher={Royal Society of Chemistry}
}

@article{Scaffold,
  title={The properties of known drugs. 1. Molecular frameworks},
  author={Bemis, Guy W and Murcko, Mark A},
  journal={Journal of medicinal chemistry},
  volume={39},
  number={15},
  pages={2887--2893},
  year={1996},
  publisher={ACS Publications}
}

@article{GIN,
  title={How powerful are graph neural networks?},
  author={Xu, Keyulu and Hu, Weihua and Leskovec, Jure and Jegelka, Stefanie},
  journal={arXiv preprint arXiv:1810.00826},
  year={2018}
}

@article{Morgan,
  title={Extended-connectivity fingerprints},
  author={Rogers, David and Hahn, Mathew},
  journal={Journal of chemical information and modeling},
  volume={50},
  number={5},
  pages={742--754},
  year={2010},
  publisher={ACS Publications}
}

@article{RDKit,
  title={RDKit: A software suite for cheminformatics, computational chemistry, and predictive modeling},
  author={Landrum, Greg and others},
  journal={Greg Landrum},
  volume={8},
  number={31.10},
  pages={5281},
  year={2013}
}

@article{MetaLearning,
  title={Learning to reinforcement learn},
  author={Wang, Jane X and Kurth-Nelson, Zeb and Tirumala, Dhruva and Soyer, Hubert and Leibo, Joel Z and Munos, Remi and Blundell, Charles and Kumaran, Dharshan and Botvinick, Matt},
  journal={arXiv preprint arXiv:1611.05763},
  year={2016}
}

@article{Memorization,
  title={Meta-learning without memorization},
  author={Yin, Mingzhang and Tucker, George and Zhou, Mingyuan and Levine, Sergey and Finn, Chelsea},
  journal={arXiv preprint arXiv:1912.03820},
  year={2019}
}

@book{Kernels,
  title={Learning with kernels: support vector machines, regularization, optimization, and beyond},
  author={Sch{\"o}lkopf, Bernhard and Smola, Alexander J},
  year={2002},
  publisher={MIT press}
}

@article{AIDrugDiscovery,
  title={Applications of machine learning in drug discovery and development},
  author={Vamathevan, Jessica and Clark, Dominic and Czodrowski, Paul and Dunham, Ian and Ferran, Edgardo and Lee, George and Li, Bin and Madabhushi, Anant and Shah, Parantu and Spitzer, Michaela and others},
  journal={Nature reviews Drug discovery},
  volume={18},
  number={6},
  pages={463--477},
  year={2019},
  publisher={Nature Publishing Group UK London}
}

@article{GNNs,
  title={Molecular property prediction based on graph structure learning},
  author={Zhao, Bangyi and Xu, Weixia and Guan, Jihong and Zhou, Shuigeng},
  journal={Bioinformatics},
  volume={40},
  number={5},
  pages={btae304},
  year={2024},
  publisher={Oxford University Press}
}

@article{MDL,
  title={Reoptimization of MDL keys for use in drug discovery},
  author={Durant, Joseph L and Leland, Burton A and Henry, Douglas R and Nourse, James G},
  journal={Journal of chemical information and computer sciences},
  volume={42},
  number={6},
  pages={1273--1280},
  year={2002},
  publisher={ACS Publications}
}

@inproceedings{KFold,
  title={A study of cross-validation and bootstrap for accuracy estimation and model selection},
  author={Kohavi, Ron and others},
  booktitle={Ijcai},
  volume={14},
  pages={1137--1145},
  year={1995},
  organization={Montreal, Canada}
}

@article{MolCLR,
  title={Molecular contrastive learning of representations via graph neural networks},
  author={Wang, Yuyang and Wang, Jianren and Cao, Zhonglin and Barati Farimani, Amir},
  journal={Nature Machine Intelligence},
  volume={4},
  number={3},
  pages={279--287},
  year={2022},
  publisher={Nature Publishing Group UK London}
}

@inproceedings{AutoMolCo,
  title={Automated molecular concept generation and labeling with large language models},
  author={Zhang, Zimin and Wu, Qianli and Xia, Botao and Sun, Fang and Hu, Ziniu and Sun, Yizhou and Zhang, Shichang},
  booktitle={Proceedings of the 31st International Conference on Computational Linguistics},
  pages={6918--6936},
  year={2025}
}

@article{MolEvolve,
  title={MolEvolve: LLM-Guided Evolutionary Search for Interpretable Molecular Optimization},
  author={Chen, Xiangsen and Wu, Ruilong and Lan, Yanyan and Ma, Ting and Liu, Yang},
  journal={arXiv preprint arXiv:2603.24382},
  year={2026}
}

@inproceedings{MoleBERT,
  title={Mole-bert: Rethinking pre-training graph neural networks for molecules},
  author={Xia, Jun and Zhao, Chengshuai and Hu, Bozhen and Gao, Zhangyang and Tan, Cheng and Liu, Yue and Li, Siyuan and Li, Stan Z},
  booktitle={The Eleventh International Conference on Learning Representations},
  year={2023}
}

@article{MLP,
  title={Learning representations by back-propagating errors},
  author={Rumelhart, David E and Hinton, Geoffrey E and Williams, Ronald J},
  journal={nature},
  volume={323},
  number={6088},
  pages={533--536},
  year={1986},
  publisher={Nature Publishing Group UK London}
}

@article{Chemberta,
  title={ChemBERTa: large-scale self-supervised pretraining for molecular property prediction},
  author={Chithrananda, Seyone and Grand, Gabriel and Ramsundar, Bharath},
  journal={arXiv preprint arXiv:2010.09885},
  year={2020}
}

@article{PYG,
  title={Fast graph representation learning with PyTorch Geometric},
  author={Fey, Matthias and Lenssen, Jan Eric},
  journal={arXiv preprint arXiv:1903.02428},
  year={2019}
}

@article{GPT4,
  title={Gpt-4 technical report},
  author={Achiam, Josh and Adler, Steven and Agarwal, Sandhini and Ahmad, Lama and Akkaya, Ilge and Aleman, Florencia Leoni and Almeida, Diogo and Altenschmidt, Janko and Altman, Sam and Anadkat, Shyamal and others},
  journal={arXiv preprint arXiv:2303.08774},
  year={2023}
}

@article{Galactica,
  title={Galactica: A large language model for science},
  author={Taylor, Ross and Kardas, Marcin and Cucurull, Guillem and Scialom, Thomas and Hartshorn, Anthony and Saravia, Elvis and Poulton, Andrew and Kerkez, Viktor and Stojnic, Robert},
  journal={arXiv preprint arXiv:2211.09085},
  year={2022}
}

@article{Falcon,
  title={The falcon series of open language models},
  author={Almazrouei, Ebtesam and Alobeidli, Hamza and Alshamsi, Abdulaziz and Cappelli, Alessandro and Cojocaru, Ruxandra and Debbah, M{\'e}rouane and Goffinet, {\'E}tienne and Hesslow, Daniel and Launay, Julien and Malartic, Quentin and others},
  journal={arXiv preprint arXiv:2311.16867},
  year={2023}
}

@article{Chemllm,
  title={Chemllm: A chemical large language model},
  author={Zhang, Di and Liu, Wei and Tan, Qian and Chen, Jingdan and Yan, Hang and Yan, Yuliang and Li, Jiatong and Huang, Weiran and Yue, Xiangyu and Ouyang, Wanli and others},
  journal={arXiv preprint arXiv:2402.06852},
  year={2024}
}

@article{LSTM,
  title={Long short-term memory},
  author={Hochreiter, Sepp and Schmidhuber, J{\"u}rgen},
  journal={Neural computation},
  volume={9},
  number={8},
  pages={1735--1780},
  year={1997},
  publisher={MIT press}
}

@inproceedings{MPNN,
  title={Neural message passing for quantum chemistry},
  author={Gilmer, Justin and Schoenholz, Samuel S and Riley, Patrick F and Vinyals, Oriol and Dahl, George E},
  booktitle={International conference on machine learning},
  pages={1263--1272},
  year={2017},
  organization={Pmlr}
}

@article{DMPNN,
  title={Analyzing learned molecular representations for property prediction},
  author={Yang, Kevin and Swanson, Kyle and Jin, Wengong and Coley, Connor and Eiden, Philipp and Gao, Hua and Guzman-Perez, Angel and Hopper, Timothy and Kelley, Brian and Mathea, Miriam and others},
  journal={Journal of chemical information and modeling},
  volume={59},
  number={8},
  pages={3370--3388},
  year={2019},
  publisher={ACS Publications}
}

@article{AttentiveFP,
  title={Pushing the boundaries of molecular representation for drug discovery with the graph attention mechanism},
  author={Xiong, Zhaoping and Wang, Dingyan and Liu, Xiaohong and Zhong, Feisheng and Wan, Xiaozhe and Li, Xutong and Li, Zhaojun and Luo, Xiaomin and Chen, Kaixian and Jiang, Hualiang and others},
  journal={Journal of medicinal chemistry},
  volume={63},
  number={16},
  pages={8749--8760},
  year={2020},
  publisher={ACS Publications}
}

@article{GROVER,
  title={Self-supervised graph transformer on large-scale molecular data},
  author={Rong, Yu and Bian, Yatao and Xu, Tingyang and Xie, Weiyang and Wei, Ying and Huang, Wenbing and Huang, Junzhou},
  journal={Advances in neural information processing systems},
  volume={33},
  pages={12559--12571},
  year={2020}
}

@inproceedings{MAML,
  title={Model-agnostic meta-learning for fast adaptation of deep networks},
  author={Finn, Chelsea and Abbeel, Pieter and Levine, Sergey},
  booktitle={International conference on machine learning},
  pages={1126--1135},
  year={2017},
  organization={PMLR}
}

@inproceedings{CMPNN,
  title={Communicative representation learning on attributed molecular graphs},
  author={Song, Ying and Zheng, Shuangjia and Niu, Zhangming and Fu, Zhang-Hua and Lu, Yutong and Yang, Yuedong},
  booktitle={29th International Joint Conference on Artificial Intelligence and the 17th Pacific Rim International Conference on Artificial Intelligence (IJCAI-PRICAI2020)},
  year={2020},
  organization={International Joint Conferences on Artificial Intelligence Organization}
}

@article{AttrMask,
  title={Strategies for pre-training graph neural networks},
  author={Hu, Weihua and Liu, Bowen and Gomes, Joseph and Zitnik, Marinka and Liang, Percy and Pande, Vijay and Leskovec, Jure},
  journal={arXiv preprint arXiv:1905.12265},
  year={2019}
}

@article{GraphCL,
  title={Graph contrastive learning with augmentations},
  author={You, Yuning and Chen, Tianlong and Sui, Yongduo and Chen, Ting and Wang, Zhangyang and Shen, Yang},
  journal={Advances in neural information processing systems},
  volume={33},
  pages={5812--5823},
  year={2020}
}

@article{GraphMVP,
  title={Pre-training molecular graph representation with 3d geometry},
  author={Liu, Shengchao and Wang, Hanchen and Liu, Weiyang and Lasenby, Joan and Guo, Hongyu and Tang, Jian},
  journal={arXiv preprint arXiv:2110.07728},
  year={2021}
}

@inproceedings{3DInfomax,
  title={3d infomax improves gnns for molecular property prediction},
  author={St{\"a}rk, Hannes and Beaini, Dominique and Corso, Gabriele and Tossou, Prudencio and Dallago, Christian and G{\"u}nnemann, Stephan and Li{\`o}, Pietro},
  booktitle={International conference on machine learning},
  pages={20479--20502},
  year={2022},
  organization={PMLR}
}

@article{MetaGradient,
  title={Meta-gradient reinforcement learning},
  author={Xu, Zhongwen and van Hasselt, Hado P and Silver, David},
  journal={Advances in neural information processing systems},
  volume={31},
  year={2018}
}

\clearpage
\appendix
\setcounter{secnumdepth}{2}
\renewcommand{\thefigure}{\Alph{section}\arabic{figure}}
\renewcommand{\thetable}{\Alph{section}\arabic{table}}
\numberwithin{equation}{section}
\makeatletter
\@addtoreset{figure}{section}
\@addtoreset{table}{section}
\makeatother
\setcounter{section}{0}
\setcounter{figure}{0}
\setcounter{table}{0}
\setcounter{equation}{0}

\section{Additional Method Details}
In this section, we provide supplementary explanations regarding the methodology of the main text.

\subsection{Input and Processing of Feature Representations}

First, we modify the input module of the original learner architecture to ensure that the MLP \cite{MLP} learner can extract state representations of the related task. In the "Catch" environment, a ball descends by one unit per frame, and the learner needs to maneuver a paddle horizontally to catch it at the lowest point. At the implementation level, the learner receives information via a render function. Acting essentially as a "pixel renderer," this function can be conceptualized as generating the "current visual state" observed by the learner. The state comprises four variables: the $x$ and $y$ coordinates of the ball, and the $x$ and $y$ coordinates of the paddle. The render function generates the entire coordinate grid and leverages jax.vmap to compute the value of each pixel in parallel. Finally, it reshapes these values into a 2D image, returning a tensor of shape $(10, 5, 1)$, which represents a $10 \times 5$ pixel grayscale image.

Fundamentally, the "observations" ($O_t$) provided to the learner and meta-network are unified mathematical tensors rather than domain-specific semantic modalities. The universality of this architecture is exemplified by the Disco103 algorithm, which autonomously discovered optimal learning rules across 103 environments characterized by highly heterogeneous observation spaces—meaning they possessed vastly different dynamic rendering mechanisms. Consequently, the learner is inherently "feature-agnostic" and "domain-agnostic". As long as the observation states are strictly aligned to the standard underlying floating-point tensor format, the learner can correctly process this information.

Building upon the underlying implementation of JAX arrays and the unified floating-point format, we devised a feature extraction pipeline tailored for molecular property prediction to process the learner's input. Specifically, the topological features extracted by the GNN, the molecular fingerprints, and the physicochemical descriptors derived via RDKit are strictly normalized, aligned, and concatenated along the feature dimension. This design matches the ingestion mechanism of the underlying MLP network in terms of both tensor shape and data type, thereby enabling the learner to extract structural and physicochemical representations within a unified high-dimensional chemical feature space.

\subsection{GNN Pre-training and Comprehensive Feature Extraction}

Given that the input representations for the learner during meta-training rely on 1D vectors (or fixed-dimensional feature matrices) within the JAX architecture, the SMILES strings in the dataset necessitate further processing. Molecules are fundamentally attributed graphs, and the neighborhood aggregation mechanism of GNNs matches the chemical intuition that an atom's properties are affected by its local chemical environment. In the initial phase of the pipeline, DiscoMol rapidly pre-trains a GNN to extract molecular topological features. Moreover, to circumvent the representational bottlenecks of relying exclusively on GNNs, DiscoMol leverages the RDKit library to further transform the SMILES strings into traditional feature vectors, such as molecular fingerprints.

\begin{figure*}[t]
    \centering
    \includegraphics[width=0.98\textwidth]{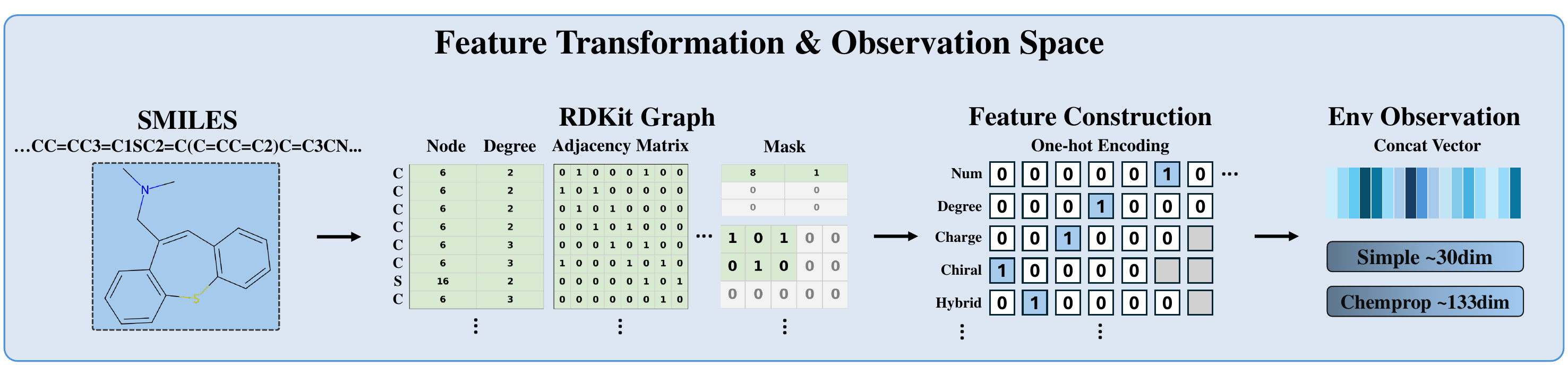}
    \caption{Feature preprocessing pipeline for GNN training. The process illustrates the conversion of SMILES strings into molecular graph representations using the RDKit library, followed by the one-hot encoding of atom attributes (such as charge and chirality). The resulting concatenated vectors serve as the environment observation space, yielding either a $\sim$30-dim simple or a $\sim$133-dim Chemprop-style representation.}
    \label{fig:graph_native1}
\end{figure*}

\subsubsection{GNN Pre-training Methodology}

DiscoMol processes the molecular graph topology by converting SMILES strings into graph structures for GNN training. This procedure primarily involves the following (Fig.~\ref{fig:graph_native1}):

\begin{itemize}
\item Defining node attributes, including atomic number, degree (connectivity), formal charge, chirality, hybridization, and aromaticity.
\item Applying one-hot encoding, followed by the concatenation and normalization of these encoded features.
\item Leveraging RDKit to parse molecules and iterate over atoms and bonds, converting them into PyTorch Geometric (PyG \cite{PYG}) Data objects.
\end{itemize}

{\bf Balanced Weight Sampling:} For highly imbalanced binary classification datasets such as HIV, balanced weight sampling is imperative during GNN pre-training to prevent the model from converging to local optima.

{\bf Model Definition and Pre-training:} We instantiate a GNN model utilizing either a Graph Isomorphism Network (GIN \cite{GIN}) or a Directed Message Passing Neural Network (DMPNN \cite{DMPNN}) as the backbone. The specific architecture is selected based on its empirical adaptation to the given downstream task (e.g., DMPNN is employed for BACE, HIV, and ClinTox). The corresponding encoder is constructed to transform the topological graphs (nodes and edges) into fixed-dimensional vectors, exposing a GetEmbedding function for subsequent feature extraction. Finally, DiscoMol executes a fine-tuning loop for the selected GNN, which encompasses:

\begin{itemize}
\item Iterative operations including batched data loading, forward propagation, loss computation, and backpropagation.
\item Optimizing the encoder with class-weighted binary cross-entropy for classification, or Kullback-Leibler (KL) divergence between the predicted bin distribution and Gaussian-smoothed targets for binned regression.
\end{itemize}

\subsubsection{Comprehensive Feature Extraction and Multimodal Fusion}

DiscoMol executes the extraction of traditional features: leveraging RDKit library functions, it transforms the SMILES strings within the dataset into vectorized representations, including molecular fingerprints and physicochemical descriptors. This procedure entails:

\begin{itemize}
\item Initializing configurations and computing dimensions to establish the total length of the final output vector.
\item Utilizing RDKit functions to convert each SMILES string into its corresponding physicochemical representations.
\item Executing essential post-processing steps: numerical sanitization, safety validations, and missing value imputation (using the median).
\end{itemize}

Following these preparatory phases, DiscoMol proceeds with multimodal feature fusion. This aims to endow the learner with richer, multi-dimensional features, thereby circumventing the representational bottlenecks inherent in single-modality features. While GNNs excel at extracting topological structures, they are highly susceptible to "scaffold overfitting" in few-shot scenarios and suffer from inherent perceptual blind spots when calculating macroscopic physical quantities. Meanwhile, traditional molecular fingerprints, despite their precision in matching local substructures, are constrained by high-dimensional sparsity and consequently lack out-of-distribution (OOD) generalization capabilities. Furthermore, while RDKit physicochemical descriptors provide rigorous macroscopic thermodynamic priors, they lose the spatial information of the molecule. To address these limitations, we engineered a Multimodal Feature Space.

\begin{figure*}[t]
    \centering
    \includegraphics[width=0.9\textwidth]{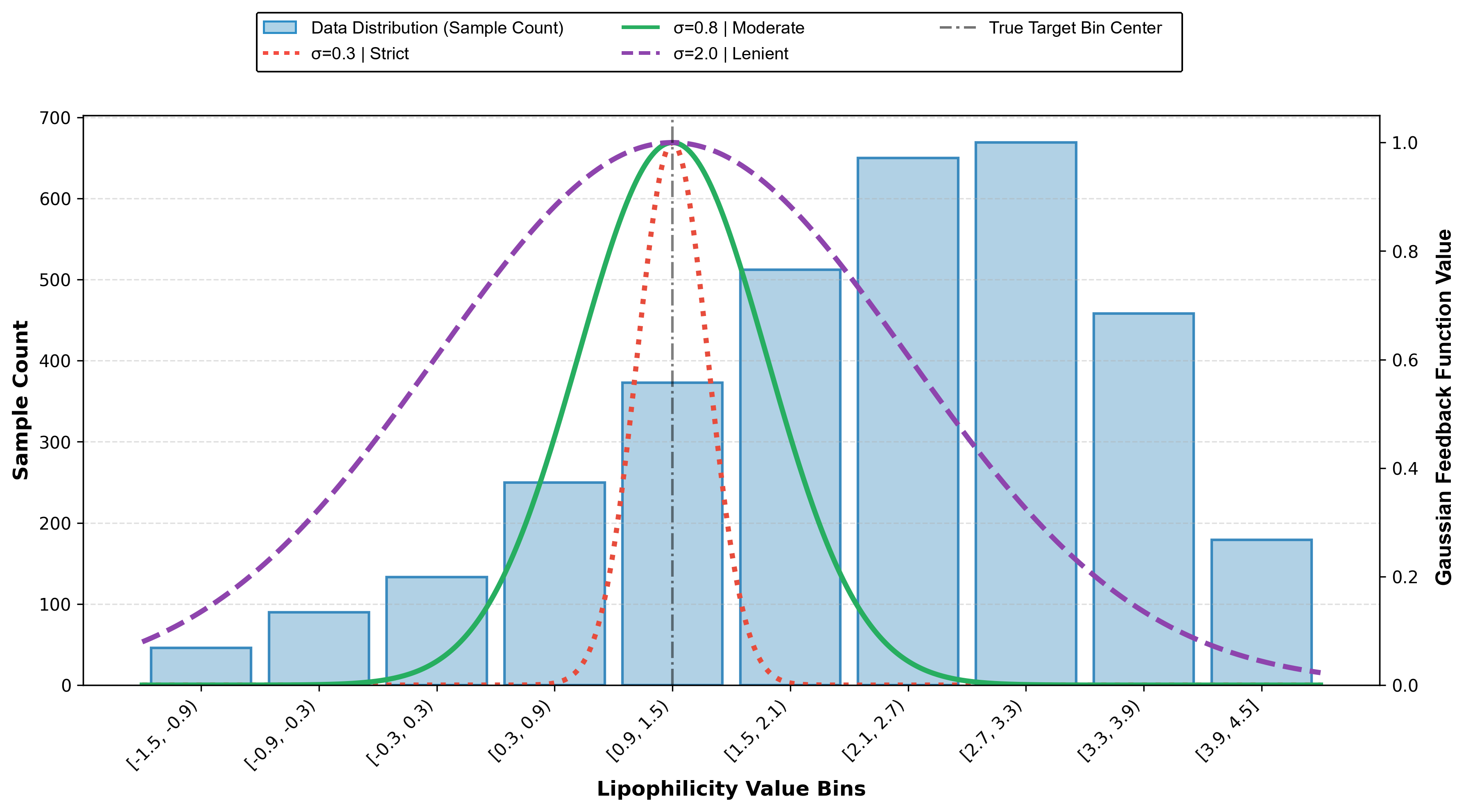} 
    \caption{Impact of tolerance parameter $\sigma$ on the Gaussian kernel feedback function. The histogram illustrates the data distribution of the lipophilicity dataset across 10 equidistant bins. The superimposed curves represent the learner's feedback profiles under varying configurations of the tolerance parameter $\sigma$. An increased $\sigma$ value (e.g., the purple dashed curve) permits the learner to accrue relatively high feedback even when its predicted bin deviates significantly from the true target bin center (the grey dash-dotted line). Conversely, a smaller $\sigma$ value imposes a strict penalty, where predictive deviations precipitate a precipitous decline in the acquired feedback.}
    \label{fig:sigma}
\end{figure*}

\subsection{Dynamic Balanced Sampling Strategy}

We also focused on designing the molecular sampling strategy within the environment, encapsulating its implementation within the Environment class.

In classification scenarios, particularly when processing datasets characterized by severe positive-negative class imbalance, traditional random batch training exhibits a critical vulnerability. Driven by the objective of quickly accruing high-accuracy feedback, the model becomes highly susceptible to blindly predicting the majority class (e.g., HIV-negative samples)—thereby inevitably collapsing into local optima.

Random sampling also introduces a "mean prediction" problem for regression tasks, as the volume of samples clustered around the mean significantly outweighs those situated at the distribution's tails. In regression benchmarks like FreeSolv, where feedback is predicated on a Gaussian distribution (Fig.~\ref{fig:sigma}), any attempt by the meta-network to guide the learner toward precise predictions during early training inevitably yields frequent errors. The learner will also be penalized for low scores due to the complexity of the chemical space and high gradient variance. Consequently, after merely a few iterations, the meta-network mathematically exploits the objective, identifying a fail-safe strategy to secure continuous feedback: perpetually outputting the global average of the entire dataset. Analyzed through the lens of probabilistic expectation, this continuous mean prediction serves as a statistical shortcut. Always outputting the mean, never getting a perfect score, and never getting a very low negative score, is the fastest and most consistent way to get a decent overall score. Evidently, this strategy severely caps the model's performance ceiling. Based on principles of statistics rather than genuine feature learning, the learner ignores the underlying molecular representations. Consequently, it exhibits a profound lack of generalization capability, particularly when confronted with test sets generated via strictly partitioned scaffold splits.

To address this issue, we designed a "Dynamic Balanced Sampling" strategy. Specifically, in classification tasks, DiscoMol automatically determines the sampling strategy based on the data distribution of the training set. For tasks with severe class imbalance, such as HIV and ClinTox, we separate the positive and negative sample pools at the underlying environment level. During each state transition (step), the environment enforces a balanced ratio when drawing the next molecular sample for the learner. Conversely, for datasets with relatively balanced distributions, such as BACE, forced balanced sampling is not employed in order to preserve the randomness of natural sampling.

In regression tasks, we employ uniform-width binning and equal-probability bin selection. By sampling from a balanced partition of the target value range, we mitigate the under-sampling of extreme and tail samples, enabling the model to learn the overall data distribution more comprehensively and robustly.

\begin{algorithm}[!t]
\caption{Dynamic Balanced Sampling Strategy in DiscoMol}
\label{alg:dynamic_sampling}
\textbf{Input}: Dataset $\mathcal{D}$ with labels
$Y=\{Y_i\}_{i=0}^{|\mathcal{D}|-1}$;
task type
$\mathcal{T}\in\{\mathrm{Classification},\mathrm{Regression}\}$;
imbalance threshold $\delta_{\mathrm{imb}}$ (default $3.5$);
number of regression bins $Q$\par

\begin{algorithmic}[1]
\STATE $\mathcal{I}\gets
\{0,\ldots,|\mathcal{D}|-1\}$

\IF{$\mathcal{T}=\mathrm{Classification}$}
    \STATE $N_{+}\gets\sum_{i\in\mathcal{I}}
    \mathbb{I}(Y_i=1)$
    \STATE $N_{-}\gets\sum_{i\in\mathcal{I}}
    \mathbb{I}(Y_i=0)$
    \STATE $N_{\min}\gets\min(N_{+},N_{-})$

    \IF{$N_{\min}=0$}
        \STATE $\mathrm{UseBalanced}\gets\mathrm{False}$
    \ELSE
        \STATE $\rho\gets
        \dfrac{\max(N_{+},N_{-})}{N_{\min}}$
        \STATE $\mathrm{UseBalanced}\gets
        (\rho>\delta_{\mathrm{imb}})$

        \IF{$\mathrm{UseBalanced}$}
            \STATE $\mathcal{P}_{+}\gets
            \{i\in\mathcal{I}\mid Y_i=1\}$
            \STATE $\mathcal{P}_{-}\gets
            \{i\in\mathcal{I}\mid Y_i=0\}$
        \ENDIF
    \ENDIF

\ELSIF{$\mathcal{T}=\mathrm{Regression}$}
    \STATE $\mathrm{UseBalanced}\gets\mathrm{True}$
    \STATE Partition the range of $Y$ into
    $Q$ equal-width bins $\{B_q\}_{q=1}^{Q}$
    \FOR{$q=1$ to $Q$}
        \STATE $\mathcal{M}_{q}\gets
        \{i\in\mathcal{I}\mid Y_i\in B_q\}$
        \STATE $C_q\gets|\mathcal{M}_{q}|$
    \ENDFOR
    \STATE $\mathcal{A}\gets
    \{q\in\{1,\ldots,Q\}\mid C_q>0\}$
\ENDIF

\STATE \textbf{Function} \textsc{SampleMolecule}()

\IF{\textbf{not} $\mathrm{UseBalanced}$}
    \STATE \textbf{return}
    $idx\sim\mathrm{Uniform}(\mathcal{I})$
    \COMMENT{Natural random sampling}

\ELSIF{$\mathcal{T}=\mathrm{Classification}$}
    \STATE $c\sim\mathrm{Bernoulli}(0.5)$
    \COMMENT{Select either class equally}
    \IF{$c=1$}
        \STATE \textbf{return}
        $idx\sim\mathrm{Uniform}(\mathcal{P}_{+})$
    \ELSE
        \STATE \textbf{return}
        $idx\sim\mathrm{Uniform}(\mathcal{P}_{-})$
    \ENDIF

\ELSIF{$\mathcal{T}=\mathrm{Regression}$}
    \STATE $q\sim\mathrm{Uniform}(\mathcal{A})$
    \COMMENT{Select a non-empty bin equally}
    \STATE \textbf{return}
    $idx\sim\mathrm{Uniform}(\mathcal{M}_{q})$
    \COMMENT{Sample uniformly within the bin}
\ENDIF
\end{algorithmic}
\end{algorithm}

Algorithm~\ref{alg:dynamic_sampling} describes the sampling strategy used to control the label distribution observed during training. Let $\mathcal{D}$ denote the molecular dataset and $Y=\{Y_i\}_{i=0}^{|\mathcal{D}|-1}$ its labels, where $Y_i$ is the label of molecule $i$ and $|\mathcal{D}|$ is the number of molecules. The set $\mathcal{I}$ contains all molecule indices. The task type is denoted by $\mathcal{T}$, while $\mathrm{UseBalanced}$ is a Boolean variable indicating whether balanced sampling is enabled.

For classification, $N_{+}$ and $N_{-}$ denote the numbers of positive and negative molecules, respectively. The indicator function $\mathbb{I}(\cdot)$ equals one when its argument is true and zero otherwise. The quantity $N_{\min}$ is the size of the minority class. If $N_{\min}=0$, balanced sampling is disabled because one of the two class-specific index sets is empty. Otherwise, the class-imbalance ratio is calculated as
\begin{equation}
\rho=
\frac{\max(N_{+},N_{-})}
{\min(N_{+},N_{-})}.
\end{equation}
Balanced sampling is activated only when $\rho$ exceeds the imbalance threshold $\delta_{\mathrm{imb}}$, which is set to $3.5$ by default. In this case, $\mathcal{P}_{+}$ and $\mathcal{P}_{-}$ store the indices of the positive and negative molecules. If the threshold is not exceeded, molecules are sampled uniformly from $\mathcal{I}$, thereby retaining the natural class distribution.

For regression, the continuous training-label range is divided into $Q$ equal-width bins, denoted by $\{B_q\}_{q=1}^{Q}$. For each bin, $\mathcal{M}_q$ contains the indices of the molecules whose labels fall within $B_q$, and $C_q=|\mathcal{M}_q|$ denotes its sample count. The set $\mathcal{A}$ contains the indices of all non-empty bins. This mapping is constructed once before sampling and allows molecule indices to be retrieved without repeatedly searching the complete dataset.

The function \textsc{SampleMolecule} applies the initialized strategy. When balanced sampling is disabled, an index $idx$ is drawn uniformly from the complete index set $\mathcal{I}$. For classification with balanced sampling, the binary variable $c\sim\mathrm{Bernoulli}(0.5)$ selects the positive or negative class with equal probability. A molecule is then sampled uniformly from $\mathcal{P}_{+}$ or $\mathcal{P}_{-}$ according to the value of $c$. For regression, a non-empty bin $q$ is first selected uniformly from $\mathcal{A}$, followed by uniform sampling from its molecule-index set $\mathcal{M}_q$. Thus, every non-empty label interval receives the same sampling probability, while the samples within each interval remain randomly selected.

\begin{algorithm}[!t]
\caption{K-Fold Fast Training and Ensemble Evaluation in DiscoMol}
\label{alg:kfold_training}

\textbf{Input}: Support pool
$\mathcal{S}=\mathcal{D}_{tr}\cup\mathcal{D}_{va}$;
test set $\mathcal{D}_{te}$;
selected update rule $\eta^{*}$\par
\textbf{Parameters}: Number of folds $F$;
fast-training budget $H$;
rollout length $L$;
validation interval $I$;
selected ensemble size $K$;
task type $\mathcal{T}$\par
\textbf{Output}: Full-ensemble and selected-ensemble predictions

\begin{algorithmic}[1]
\STATE $\{(\mathcal{S}_{f}^{tr},\mathcal{S}_{f}^{va})\}_{f=1}^{F}
\leftarrow
\textsc{StratifiedKFold}(\mathcal{S},F,\mathcal{T})$
\STATE $U\leftarrow\lceil H/L\rceil$
\STATE $\mathcal{P}\leftarrow\emptyset$,
$\mathcal{V}\leftarrow\emptyset$

\FOR{$f=1$ to $F$}
    \STATE $w_f^{(0)}
    \leftarrow\textsc{InitializePredictor}(f)$
    \STATE $(v_f^{*},w_f^{*})
    \leftarrow(-\infty,w_f^{(0)})$

    \FOR{$u=1$ to $U$}
        \STATE $\ell_u\leftarrow
        \min\{L,H-(u-1)L\}$
        \STATE $\tau_{f,u}\leftarrow
        \textsc{Rollout}
        (\mathcal{E}(\mathcal{S}_{f}^{tr}),
        w_f^{(u-1)},\ell_u)$
        \STATE $w_f^{(u)}\leftarrow
        \textsc{LearnerStep}
        (w_f^{(u-1)},\tau_{f,u};\eta^{*})$

        \IF{$u\bmod I=0$ \textbf{or} $u=U$}
            \STATE $v_{f,u}\leftarrow
            \textsc{ValScore}
            (w_f^{(u)},\mathcal{S}_{f}^{va},\mathcal{T})$
            \IF{$v_{f,u}>v_f^{*}$}
                \STATE $(v_f^{*},w_f^{*})
                \leftarrow(v_{f,u},w_f^{(u)})$
            \ENDIF
        \ENDIF
    \ENDFOR

    \STATE $\mathbf{p}_f\leftarrow
    \textsc{Predict}(w_f^{*},\mathcal{D}_{te},\mathcal{T})$
    \STATE $\mathcal{P}[f]\leftarrow\mathbf{p}_f$
    \STATE $\mathcal{V}[f]\leftarrow v_f^{*}$
\ENDFOR

\STATE $\bar{\mathbf{p}}_{\mathrm{full}}
\leftarrow F^{-1}\sum_{f=1}^{F}\mathcal{P}[f]$

\STATE $\mathcal{I}_{\mathrm{sel}}\leftarrow
\textsc{SelectByValidation}(\mathcal{V},K)$

\STATE $\bar{\mathbf{p}}_{\mathrm{sel}}
\leftarrow E^{-1}
\sum_{f\in\mathcal{I}_{\mathrm{sel}}}\mathcal{P}[f]$

\STATE $(Q_{\mathrm{full}},Q_{\mathrm{sel}})
\leftarrow\textsc{TestMetrics}
(\bar{\mathbf{p}}_{\mathrm{full}},
\bar{\mathbf{p}}_{\mathrm{sel}},
\mathcal{D}_{te},\mathcal{T})$

\STATE \textbf{return}
$\bar{\mathbf{p}}_{\mathrm{full}},
\bar{\mathbf{p}}_{\mathrm{sel}},
Q_{\mathrm{full}},Q_{\mathrm{sel}}$
\end{algorithmic}
\end{algorithm}

\subsection{K-Fold Fast Training and Ensemble Evaluation}

DiscoMol uses the selected update rule to train multiple lightweight predictors under a K-Fold protocol. During fast training, validation-based checkpointing is applied to retain a suitable predictor state for each fold and to reduce sensitivity to later training fluctuations.

Algorithm~\ref{alg:kfold_training} summarizes this procedure. After meta-training, the selected update rule $\eta^{*}$ trains $F$ newly initialized predictors. The support pool $\mathcal{S}=\mathcal{D}_{tr}\cup\mathcal{D}_{va}$ is partitioned into $F$ stratified folds. Each fold is used once for validation, while the remaining folds form the corresponding fast-training set. Stratification uses class labels for classification and discrete target bins for regression.

For fold $f$, $w_f^{(u)}$ denotes the predictor parameters after update $u$. The training budget $H$ is divided into $U=\lceil H/L\rceil$ updates, each using a trajectory $\tau_{f,u}$ of at most $L$ molecular interactions. The rule $\eta^{*}$ guides \textsc{LearnerStep} in updating the predictor. Validation is performed every $I$ updates, and $w_f^{*}$ stores the checkpoint with the highest validation score. \textsc{ValScore} uses ROC-AUC for classification and negative RMSE for regression, so larger values consistently indicate better validation performance.

Each fold predictor produces a test prediction vector $\mathbf{p}_f$. The full ensemble averages the predictions from all $F$ predictors. We also report a validation-selected ensemble formed by averaging $K$ predictors selected according to their validation scores. Predictor selection does not access test labels; the test set is used only to compute the final evaluation metrics.

\subsection{Complete Learner and Meta-Network Objectives}
\label{sec:complete_objectives}

We distinguish the meta-learned target generator from the parameter optimizer used by the learner. The meta-network \(G_{\eta}\) generates trajectory-conditioned training targets, but does not directly produce gradients, parameter increments, or updated learner parameters. A fixed Adam-style optimizer applies the gradients induced by these targets. We refer to their composition as the \emph{meta-learned update mechanism}.

\paragraph{Learner outputs.}
Following DiscoRL \cite{DiscoRL}, the learner produces five outputs at each trajectory step \(i\). The policy output \(\pi_i\) defines a categorical distribution over the available prediction actions, corresponding to molecular classes or regression bins in DiscoMol. The observation-conditioned output \(y_i\) and action-conditioned output \(z_{i,a}\) are auxiliary categorical predictions whose semantics are shaped by meta-training. The component \(z_{i,a_i}\) is selected using the recorded action \(a_i\). The output \(p_{i,a}\) predicts the policy distribution at the successor observation after action \(a\), while \(q_{i,a}\) is a categorical action-value output whose expectation estimates future feedback. Each distribution is obtained by applying softmax to its corresponding logits. To avoid confusion with the molecular ground-truth label, the latter is denoted by
\(y_i^{\mathrm{gt}}\).

\paragraph{Trajectory-conditioned target generation.}
For the \(n\)-th inner update of learner \(m\), the meta-network generates policy and auxiliary targets for the valid transitions
\(\mathcal{T}_{m,n}\):
\begin{equation}
\left\{
(\hat{\pi}_{m,n,i},
 \hat{y}_{m,n,i},
 \hat{z}_{m,n,i})
\right\}_{i\in\mathcal{T}_{m,n}}
=
G_{\eta}
\left(
\pi_{m,n},y_{m,n},z_{m,n};
\tau_{m,n}^{\mathrm{in}}
\right).
\label{eq:meta_target_generation}
\end{equation}
The inner trajectory supplies the observations, learner outputs, sampled actions, feedback, and terminal indicators. Only
\(\hat{\pi}\), \(\hat{y}\), and \(\hat{z}\) are generated by \(G_{\eta}\).

The outputs \(p\) and \(q\) instead use predefined temporal targets inherited from DiscoRL:
\begin{equation}
\hat{p}_{m,n,i}
=
\operatorname{sg}
\left(
\pi_{m,n,i+1}
\right),
\qquad
\hat{q}_{m,n,i}
=
\operatorname{CatProj}
\left(
\operatorname{sg}
\left(
Q_{m,n,i}^{\mathrm{Ret}}
\right)
\right),
\label{eq:fixed_auxiliary_targets}
\end{equation}
where \(\operatorname{sg}(\cdot)\) denotes stop-gradient. The Retrace target \(Q_{m,n,i}^{\mathrm{Ret}}\) is computed from the recorded feedback, discounts, importance weights, and an exponentially averaged target learner. The operator \(\operatorname{CatProj}(\cdot)\) projects the scalar target onto the categorical value support.

\paragraph{Complete learner objective.}
The per-transition learner loss is
\begin{equation}
\begin{aligned}
\ell_{m,n,i}^{\mathrm{learner}}
={}&
\alpha_{\pi}
D_{\mathrm{KL}}
\left(
\hat{\pi}_{m,n,i}
\Vert
\pi_{m,n,i}
\right)
+
\alpha_y
D_{\mathrm{KL}}
\left(
\hat{y}_{m,n,i}
\Vert
y_{m,n,i}
\right)
\\
&+
\alpha_z
D_{\mathrm{KL}}
\left(
\hat{z}_{m,n,i}
\Vert
z_{m,n,i,a_i}
\right)
\\
&+
\alpha_p(1-b_i)
D_{\mathrm{KL}}
\left(
\hat{p}_{m,n,i}
\Vert
p_{m,n,i,a_i}
\right)
\\
&+
\alpha_q
D_{\mathrm{KL}}
\left(
\hat{q}_{m,n,i}
\Vert
q_{m,n,i,a_i}
\right),
\end{aligned}
\label{eq:complete_learner_loss}
\end{equation}
where \(b_i=1\) indicates an episode-ending transition. The one-step prediction term is therefore omitted when no successor observation exists. We use \(\alpha_{\pi}=\alpha_y=\alpha_z=\alpha_p=1\) and
\(\alpha_q=0.2\). The \(q\)-value term is implemented as categorical cross-entropy, which produces the same learner gradient as the KL form because its target is stop-gradient.

The trajectory-level objective is
\begin{equation}
\mathcal{L}_{m,n}^{\mathrm{learner}}
=
\frac{
\displaystyle
\sum_{i\in\mathcal{T}_{m,n}}
\mu_i
\ell_{m,n,i}^{\mathrm{learner}}
}{
\displaystyle
\sum_{i\in\mathcal{T}_{m,n}}\mu_i+\epsilon
},
\label{eq:trajectory_learner_loss}
\end{equation}
where \(\mu_i\) masks invalid or reset positions and \(\epsilon\) prevents division by zero.

Importantly, \(G_{\eta}\) does not apply the resulting parameter update. The learner gradient is
\begin{equation}
g_{m,n}
=
\nabla_{w_m^{(n-1)}}
\mathcal{L}_{m,n}^{\mathrm{learner}}.
\end{equation}
It is transformed by the following fixed Adam-style optimizer:
\begin{align}
m_{m,n}
&=
\beta_1m_{m,n-1}
+
(1-\beta_1)g_{m,n},
\\
v_{m,n}
&=
\beta_2v_{m,n-1}
+
(1-\beta_2)g_{m,n}^{2},
\\
u_{m,n}
&=
\operatorname{clip}_{\delta}
\left(
\frac{\hat{m}_{m,n}}
{\sqrt{\operatorname{sg}[\hat{v}_{m,n}]}+\epsilon_{\mathrm{A}}}
\right),
\\
w_m^{(n)}
&=
w_m^{(n-1)}-\rho u_{m,n},
\label{eq:fixed_learner_optimizer}
\end{align}
where \(\hat m_{m,n}\) and \(\hat v_{m,n}\) are bias-corrected moment estimates, \(\rho\) is the learner learning rate, and \(\delta\) is the element-wise update bound. Stopping gradients through the second-moment denominator affects meta-gradient propagation but not the numerical forward update.

Thus, the parameter optimizer is fixed, whereas the learner objective is conditioned on targets generated by \(G_{\eta}\). Their composition defines the complete meta-learned update mechanism:
\begin{equation}
w_m^{(n)}
=
\mathcal{U}_{\eta}
\left(
w_m^{(n-1)},
\tau_{m,n}^{\mathrm{in}}
\right).
\label{eq:learned_update_mechanism}
\end{equation}

\paragraph{Meta-objective and meta-network update.}
After \(N\) inner updates, the updated learner \(w_m^{(N)}(\eta)\) performs inference on the observations stored in \(\tau_m^{\mathrm{out}}\). A separate meta-value estimator computes normalized advantage estimates \(\widetilde{A}_{m,i}\) from the recorded outer decisions and feedback. These estimates are treated as constants when differentiating the meta-objective. The outer policy loss is
\begin{equation}
\mathcal{L}_{m}^{\mathrm{PG}}
=
-\frac{1}{|\mathcal{T}_m^{\mathrm{out}}|}
\sum_{i\in\mathcal{T}_m^{\mathrm{out}}}
\operatorname{sg}
\left(
\widetilde{A}_{m,i}
\right)
\log
\pi_{w_m^{(N)}(\eta)}
\left(
a_i\mid o_i
\right).
\label{eq:outer_policy_loss}
\end{equation}

The complete meta-objective additionally includes stabilization terms:
\begin{equation}
\mathcal{L}_{m}^{\mathrm{meta}}
=
\mathcal{L}_{m}^{\mathrm{PG}}
+
\mathcal{R}_{m},
\end{equation}
where
\begin{equation}
\begin{aligned}
\mathcal{R}_{m}
={}&
\beta_{\pi}
\mathbb{E}_{\tau_m^{\mathrm{out}}}
\left[
H(\pi)
\right]
-
\beta_{yz}
\mathbb{E}_{\tau_m^{\mathrm{out}}}
\left[
H(y)+H(z_a)
\right]
\\
&+
\beta_c
\sum_{u\in\{\pi,y,z\}}
\mathbb{E}_{n}
\left[
\operatorname{Mean}
\left(
\hat{\ell}_{m,n}^{u}
\right)^2
\right]
\\
&+
\beta_{\mathrm{KL}}
\mathbb{E}_{\tau_{m,n}^{\mathrm{in}}}
\left[
D_{\mathrm{KL}}
\left(
\operatorname{sg}[\pi^{-}]
\Vert
\hat{\pi}
\right)
\right].
\end{aligned}
\label{eq:meta_regularization}
\end{equation}
Here, \(H(\cdot)\) denotes categorical entropy, \(\hat{\ell}^{u}\) denotes the raw target logits generated by the meta-network, and \(\pi^{-}\) denotes the policy of the exponentially averaged target learner. The first term controls policy entropy, the second discourages premature collapse of the auxiliary outputs, the centering term limits target magnitude, and the final KL term constrains excessive deviation from the target learner. We use
\(\beta_{\pi}=5\times10^{-4}\),
\(\beta_{yz}=\beta_c=10^{-3}\), and
\(\beta_{\mathrm{KL}}=10^{-2}\).

The gradient contributed by learner \(m\) is
\begin{equation}
g_m
=
\nabla_{\eta}
\mathcal{L}_{m}^{\mathrm{meta}}
\left(
w_m^{(N)}(\eta),\eta
\right).
\end{equation}
Although \(\eta\) is not updated within the inner loop, the sequence \(w_m^{(0)}\rightarrow\cdots\rightarrow w_m^{(N)}\) remains differentiable. Consequently,
\begin{equation}
g_m
=
\left(
\frac{\partial w_m^{(N)}}{\partial\eta}
\right)^{\!\top}
\nabla_{w_m^{(N)}}
\mathcal{L}_{m}^{\mathrm{meta}}
+
\left.
\frac{\partial
\mathcal{L}_{m}^{\mathrm{meta}}}
{\partial\eta}
\right|_{w_m^{(N)}}.
\label{eq:complete_meta_gradient}
\end{equation}
The first term differentiates through the sequence of learner updates, while the second accounts for regularizers that depend directly on the generated targets.

Finally, gradients from the \(M\) learners are averaged and applied to the meta-network using Adam:
\begin{equation}
\bar{g}
=
\frac{1}{M}
\sum_{m=1}^{M}g_m,
\qquad
\eta^{[k+1]}
=
\operatorname{Adam}
\left(
\eta^{[k]},\bar{g}
\right),
\label{eq:meta_network_update}
\end{equation}
where \(k\) indexes meta-training steps. Therefore, the learner optimizer and meta-optimizer are distinct: the former is a fixed Adam-style transformation applied to \(w_m\), whereas the latter optimizes the target-generator parameters \(\eta\) through the outer meta-objective.

\subsection{Rule Checkpoint Protocol}

The checkpoint statistic \(s_t\) is the mean feedback collected from the inner trajectories at meta-training step \(t\):
\begin{equation}
s_t
=
\frac{1}{MNLB}
\sum_{m=1}^{M}
\sum_{n=1}^{N}
\sum_{\ell=1}^{L}
\sum_{b=1}^{B}
r_{t,m,n,\ell,b}^{\mathrm{in}},
\end{equation}
where \(M\) is the number of learners, \(N\) is the number of inner trajectories per learner, \(L\) is the rollout length, and \(B\) is the environment batch size. Thus, \(s_t\) is computed entirely from feedback observed in the meta-training environment.

For each task \(\mathcal D\), we specify a feedback target \(\gamma_{\mathcal D}\) and a maximum budget \(T_{\max}\). The selected checkpoint is
\begin{equation}
t^{*}
=
\min
\left\{
t\leq T_{\max}:s_t\geq\gamma_{\mathcal D}
\right\},
\qquad
\eta^{*}=\eta_{t^{*}}.
\end{equation}
Only the first target crossing is eligible for downstream evaluation. Although additional milestones may be stored for training diagnostics, they are not ranked using validation or test performance and are not candidates for the reported result. If the target is not reached within \(T_{\max}\), the final checkpoint is used as a predefined fallback; this fallback was not invoked in the reported experiments.

The feedback targets were selected during method development from the coarse set \(\{0.70,0.75,0.80\}\), using only meta-training feedback traces. Classification tasks use targets of \(0.75\) or \(0.80\), whereas the binned regression tasks use \(0.70\) because their graded feedback converges more slowly and has a lower practically attainable level. The maximum budgets were increased when necessary to provide sufficient opportunity to reach the corresponding target. Targets and budgets were fixed before the reported multi-seed downstream evaluation, were shared by all seeds of a task.

These hyperparameters were not formally preregistered. However, their complete task-wise values are reported, and they were fixed before the reported multi-seed evaluation rather than selected retrospectively from downstream performance.

\begin{table*}[t]
\centering
{%
\small
\setlength{\tabcolsep}{2pt}
\begin{tabular*}{\textwidth}{@{\extracolsep{\fill}}lccccccc@{}}
\toprule
\multirow{2}{*}{\textbf{Settings \& Overheads}} &
\multicolumn{4}{c}{\textbf{Classification}} &
\multicolumn{3}{c}{\textbf{Regression}} \\
\cmidrule(lr){2-5} \cmidrule(lr){6-8}
& BBBP & BACE & ClinTox & HIV & FreeSolv & ESOL & Lipo \\
\midrule

\multicolumn{8}{l}{\textit{Data Partition \& Base Model}} \\
Split (Tr/Va/Te) & 1631/204/204 & 1210/151/152 & 1182/148/148 & 32901/4113/4113 & 513/64/65 & 902/113/113 & 3360/420/420 \\
GNN Model (Hidden) & GIN (256) & DMPNN (200) & DMPNN (200) & DMPNN (200) & DMPNN (200) & DMPNN (200) &DMPNN (200) \\
Pre-train Time & $<$1.0 min & $<$1.0 min & $<$1.0 min & $\sim$3.0 min & $<$1.0 min & $<$1.0 min & $<$1.0 min \\
\midrule

\multicolumn{8}{l}{\textit{Meta-Training Phase}} \\
MLP Dense Layers & (1024, 512) & (1024, 512) & (1024, 512) & (1280, 768) & (1024, 512)  & (1024, 512)  & (1024, 512)  \\
Dropout Strategy & \checkmark & $\times$ & $\times$ & $\times$ & $\times$ & $\times$ & $\times$ \\
Steps (Target) & 500 (0.80) & 800 (0.80) & 800 (0.80) & 1,000 (0.75) & 5,000 (final) & 5,000 (final) & 5,000 (final) \\
Typical Time & $<$3.0 min & $\sim$3.0 min & $\sim$3.0 min & $\sim$4.0 min & $<$15.0 min & $<$15.0 min & $<$15.0 min \\
\midrule

\multicolumn{8}{l}{\textit{Fast-Training Phase (Ensemble of 5 Predictors)}} \\
Fast Steps (Per Predictor) & 2,500 & 500 & 500 & 2,000 & 60,000 & 60,000 & 60,000 \\
Time (All Predictor) & $\sim$1.0 min & $\sim$0.5 min & $\sim$0.5 min & $\sim$1.5 min & $\sim$6.0 min & $\sim$6.0 min & $\sim$6.0 min \\
\midrule

\textbf{Total Runtime} & \textbf{$\sim$5 min} & \textbf{$\sim$5 min} & \textbf{$\sim$5 min} & \textbf{$\sim$10 min} & \textbf{$<$25 min} & \textbf{$<$25 min} & \textbf{$<$25 min} \\
\bottomrule
\end{tabular*}
}
\caption{Detailed experimental setup and computational overhead for each task. The dataset partition follows a deterministic scaffold split. All test sets are strictly reserved for final evaluation. Classification performance is evaluated by ROC-AUC and regression by RMSE. The meta-learning rate is 3e-4 for regression and 5e-4 for classification. During fast-training, five predictors are initialized with fixed random seeds (42, 1234, 2026, 3048, 8888) to ensure reproducibility.}
\label{tab:detailed_setup}
\end{table*}

\section{Additional Experiments}
This section provides further details supplementary to the experiments presented in the main text, including comprehensive dataset descriptions, experimental configurations, and additional ablation studies to demonstrate the effectiveness of the proposed modules.

\begin{table*}[t]
\centering
{%
\small
\begin{tabular*}{\textwidth}{@{\extracolsep{\fill}}llcclcc@{}}
\toprule
\textbf{Model (Feature Dim)} & \textbf{Dataset} & \textbf{Pred Size} & \textbf{Batch Size} & \textbf{Sampling Strategy} & \textbf{Training Budget} & \textbf{Time} \\
\midrule

\multirow{4}{*}{\begin{tabular}[c]{@{}l@{}}\textbf{GCN} \\ (Standard, 30-dim)\end{tabular}} 
& BBBP & 32 & 32 & Scaffold & 10,000 & $\sim$30 min \\
& BACE & 32 & 32 & Scaffold & 9,200 & $<$30 min \\
& ClinTox & 32 & 32 & Balanced (Pos/Neg) & 9,500 & $<$30 min \\
& HIV & 32 & 32 & Balanced (Pos/Neg) & 11,500 & $\sim$35 min \\
\midrule

\multirow{4}{*}{\begin{tabular}[c]{@{}l@{}}\textbf{GIN} \\ (Standard, 30-dim)\end{tabular}} 
& BBBP & 64 & 32 & Scaffold & 9,200 & $\sim$1 hour \\
& BACE & 64 & 32 & Scaffold & 4,500 & $<$30 min \\
& ClinTox & 64 & 32 & Balanced (Pos/Neg) & 2,000 & $\sim$15 min \\
& HIV & 64 & 32 & Balanced (Pos/Neg) & 13,200 & $\sim$1.5 hours \\
\midrule

\multirow{4}{*}{\begin{tabular}[c]{@{}l@{}}\textbf{DMPNN} \\ (chemprop v1, 133-dim)\end{tabular}} 
& BBBP & 64 & 16 & Balanced (Pos/Neg) & 14,250 & $\sim$2 hours \\
& BACE & 64 & 16 & Balanced (Pos/Neg) & 3,000 & $\sim$30 min \\
& ClinTox & 64 & 16 & Balanced (Pos/Neg) & 15,000 & $\sim$2 hours \\
& HIV & 64 & 16 & Balanced + Downsample (6k) & 6,000 & $\sim$45 min \\
\midrule

\multirow{4}{*}{\begin{tabular}[c]{@{}l@{}}\textbf{AttentiveFP} \\ (chemprop v1, 133-dim)\end{tabular}} 
& BBBP & 32 & 16 & Scaffold & 1,000 & $\sim$5 min \\
& BACE & 32 & 16 & Balanced (Pos/Neg) & 8,500 & $\sim$35 min \\
& ClinTox & 64 & 16 & Balanced (Pos/Neg) & 8,500 & $\sim$50 min \\
& HIV & 64 & 16 & Balanced + Downsample (6k) & 10,000 & $\sim$1 hour \\
\midrule

\multirow{4}{*}{\begin{tabular}[c]{@{}l@{}}\textbf{CMPNN} \\ (chemprop v1, 133-dim)\end{tabular}} 
& BBBP & 64 & 12 & Balanced (Pos/Neg) & 9,000 & $\sim$1h 50m \\
& BACE & 64 & 12 & Balanced (Pos/Neg) & 8,800 & $\sim$1h 50m \\
& ClinTox & 64 & 12 & Balanced (Pos/Neg) & 13,500 & $\sim$2h 40m \\
& HIV & 64 & 12 & Balanced + Downsample (6k) & 14,500 & $\sim$3 hours \\
\bottomrule
\end{tabular*}
}
\caption{Detailed experimental configurations and computational overheads for replacing the MLP base learner with various GNN architectures. The MLP base learner originally utilized 600 predictive parameters. For complex graph neural networks (DMPNN, AttentiveFP, CMPNN), chemprop v1 features \cite{DMPNN} are applied, and their batch sizes are restricted (12 or 16) due to VRAM limitations (occupying approximately 20GB). For the massive HIV dataset, support sets are downsampled to 6,000 molecules when using DMPNN and AttentiveFP to manage computational constraints.}
\label{tab:gnn_extension}
\end{table*}

\subsection{Computational Cost and Experimental Setup}

The training costs of many baseline models mentioned in the main text are not explicitly detailed in their original publications. However, it is well-established that they generally necessitate massive datasets or the support of Large Language Models (LLMs). According to publicly available information, their typical computational overheads can be summarized as follows:
\begin{itemize}
\item Molecular Graph Pre-training Models: Models such as MolCLR, AttrMask, GraphCL, and MoleBERT \cite{MolCLR, AttrMask, GraphCL, MoleBERT},  typically require millions of unlabeled molecules (e.g., the ZINC15 dataset) and take several days to complete pre-training on a single or a few V100/A100 GPUs. Models incorporating complex 3D conformations, like GraphMVP and 3DInfomax \cite{GraphMVP,3DInfomax}, demand even greater computational time on multi-GPU setups.
\item Domain-specific LLMs: Scientific and domain-specific models, such as ChemDFM-7B \cite{Chemllm} and Galactica-30B \cite{Galactica}, require pre-training on tens to hundreds of billions of scientific tokens, consuming days to several weeks on clusters comprising 32 to 128 A100 GPUs. Furthermore, models like Falcon-40B \cite{Falcon} required approximately two months of continuous training on 384 A100 GPUs.
\item Large Language Models: For LLMs like GPT-4 \cite{GPT4}, the training process is estimated to require approximately 25,000 A100 GPUs for 3 to 5 months. When utilizing newer hardware configurations, it requires roughly 8,000 H100 GPUs or 2,000 B100 GPUs for about 3 months.
\end{itemize}

Furthermore, for baseline approaches that rely on interacting with LLMs via token consumption to obtain knowledge-based reasoning results \cite{LLM4SD}, the exact time overhead is difficult to quantify. This inference process is subject to external factors, such as network quality, API latency, and token generation speed.

Despite this, we report the required meta-training steps and fast-training steps, along with the typical time overhead of DiscoMol on each task, to provide a reference comparison. Note that due to differences in underlying training methods, the number of steps should not be used as a direct basis for comparison. Additionally, since the time overhead varies across different hardware setups, these results are intended for reference only.

All experimental datasets are sourced from the MoleculeNet benchmark curated by the Pande Group at Stanford University \cite{MoleculeNet}. To ensure a fair performance comparison, we adopt presplit datasets (scaffold splits) from LLM4SD \cite{LLM4SD}. The detailed experimental setup of the proposed DiscoMol-FTP for each task is summarized in Tab.~\ref{tab:detailed_setup}. For example, on the BBBP task, a scaffold split is defined in advance, yielding 1,631 molecules for training, 204 for validation, and 204 for testing. A GIN encoder is pretrained using class-weighted binary cross-entropy to account for class imbalance. The GIN pretraining typically takes less than one minute. During meta-training, the multilayer perceptron (MLP) uses dense layers of sizes (1024, 512) and a learning rate of 3e-4. Modality dropout is applied during meta-training by randomly masking feature modalities. Meta-training runs for 500 steps and typically takes approximately three minutes. The checkpoint at which the mean meta-training feedback first reaches the pre-specified BBBP target of $0.80$ is used as the update rule for fast training downstream predictors. Each predictor is trained for 2,500 fast-training steps using one of five fixed random seeds: 42, 1234, 2026, 3048, or 8888. Training all five predictors typically takes approximately one minute. The three predictors with the highest validation AUC are selected for the final ensemble. The complete workflow typically finishes in approximately five minutes. These wall-clock estimates are approximate and should not be interpreted as being directly proportional to the stated numbers of training steps. They include data loading, feature preprocessing, device initialization, JAX compilation, and JIT warm-up, whose fixed costs can be substantial for short runs. Thus, the step counts define the reproducible computational budgets, whereas the observed runtime depends on the hardware, software environment, and compilation state.

Regarding the substitution of the underlying MLP base learner with GNN models, the meta-training difficulty, along with the computational time and space overhead, varies significantly depending on the scale and complexity of the model. The unified settings for this framework extension are as follows: the random seeds remain consistent as previously described; the learner network is configured with a hidden size of 128, 3 layers, and a learning rate of 1e-3. The combined training and validation sets form the support pool. Unlike the MLP-based rule-transfer setting, in which an update-rule checkpoint is selected at the first crossing of a pre-specified feedback target, the graph-learner experiments directly evaluate the learner participating in meta-training. Each graph learner is trained for the fixed, task-specific training budget reported in Table~\ref{tab:gnn_extension}, after which its learner state is used directly for test-set inference. These budgets were determined from preliminary meta-training feedback trajectories and then fixed before the reported evaluation; validation and test performance were not used to select the final learner state. Subsequently, the meta-trained learner is directly employed for test set inference to evaluate the efficacy of meta-training on GNNs. The specific configurations and overheads for each GNN variant are detailed in Table~\ref{tab:gnn_extension}. Taking the GCN model as an example, the network utilizes standard 30-dimensional input features and configures the predictive parameters to 32, operating with a meta-training batch size of 32. Task-specific strategies are then applied: for the BBBP and BACE datasets, a scaffold sampling strategy is employed, requiring 10,000 and 9,200 meta-training steps with computational overheads of approximately 30 minutes and under 30 minutes, respectively. Conversely, for the ClinTox and HIV datasets, a positive-negative balanced sampling strategy is adopted, completing 9,500 steps (under 30 minutes) and 11,500 steps (around 35 minutes), respectively.

Experimental Environment and Setup:
\begin{itemize}
\item Hardware: Intel Core i7-14700KF CPU, NVIDIA RTX 5090 GPU, 64 GB RAM.
\item System: NVIDIA-SMI 590.48.01, Driver 591.59, CUDA 13.1, and WSL2 on Ubuntu 24.04.
\item Software: Python 3.12, with key dependencies detailed in the requirements.txt file.
\item Reproducibility: The standard deviation of the model's performance is computed based on five independent experimental runs, utilizing random seeds 42, 1234, 2026, 3048, and 8888.
\end{itemize}

\subsection{Cross-Task Transfer to Held-Out Target Tasks}

We evaluated whether a discovered update rule could be transferred across molecular classification tasks. For each experiment, the rule was learned on a source task and then frozen before being applied to newly initialized predictors on the other three tasks. Each target task was held out from source-task meta-training, and no target-task meta-training was performed.

The target training and validation splits were used only for downstream predictor adaptation and validation-based checkpoint selection. The target test split and its labels remained held out until final evaluation. Each task retained its predefined molecular representation and evaluation protocol: BBBP used GIN-derived fused features, whereas BACE, ClinTox, and HIV used DMPNN-derived fused features. The same K-Fold and ensemble evaluation protocol was used for all transfers.

Table~\ref{tab:cross_task_rule_transfer} reports the mean test ROC-AUC and standard deviation. The \textit{DiscoMol-FTP} row gives the corresponding within-task reference obtained by meta-training and fast-training directly on each target task. The transferred rules generally produced results close to the dedicated within-task references. The transfer values ranged from 75.6--76.4\% on BBBP, 84.4--85.1\% on BACE, 90.3--90.4\% on ClinTox, and 77.9--78.8\% on HIV. These results support the view that the learned rules capture transferable update behavior rather than only task-specific information. ClinTox shows a larger gap relative to its within-task reference, indicating that transfer remains dependent on the target task.

\begin{table}[t]
    \centering
    \small
    \setlength{\tabcolsep}{0pt}
    \renewcommand{\arraystretch}{1.08}
    \begin{tabular*}{\linewidth}{@{\extracolsep{\fill}}lcccc@{}}
        \toprule
        & \multicolumn{4}{c}{Target task} \\
        \cmidrule(lr){2-5}
        Source rule & BBBP & BACE & ClinTox & HIV \\
        \midrule
        BBBP-Rule
        & -- & 84.4\(\pm\)0.5 & 90.4\(\pm\)1.4 & 77.9\(\pm\)0.4 \\
        BACE-Rule
        & 76.3\(\pm\)0.5 & -- & 90.4\(\pm\)0.7 & 78.3\(\pm\)0.7 \\
        ClinTox-Rule
        & 76.4\(\pm\)0.6
        & \textbf{85.1}\(\pm\)0.6
        & -- & \textbf{78.8}\(\pm\)0.6 \\
        HIV-Rule
        & 75.6\(\pm\)1.1
        & \textbf{85.1}\(\pm\)0.4
        & 90.3\(\pm\)0.7 & -- \\
        \midrule
        DiscoMol-FTP
        & \textbf{76.5}\(\pm\)1.4
        & 84.3\(\pm\)1.3
        & \textbf{92.2}\(\pm\)1.4
        & \textbf{78.9}\(\pm\)1.0 \\
        \bottomrule
    \end{tabular*}
    \caption{Cross-task transfer of discovered update rules on classification tasks. Higher ROC-AUC is better.}
    \label{tab:cross_task_rule_transfer}
\end{table}

\subsection{Cross-Task Transfer to Held-Out Regression Tasks}

We further evaluated rule transfer across the three molecular regression tasks. The tasks used the same binned-feedback formulation, MLP learner family, and aligned fast-training protocol, while retaining their task-specific molecular features and data splits. For each source task, the discovered update rule was frozen after meta-training and applied to newly initialized predictors on the other two tasks. No meta-training was performed on the target task.

The target training and validation splits were used for predictor adaptation and validation-based checkpoint selection, respectively. The target test split and test labels remained held out until the final evaluation. Table~\ref{tab:cross_task_regression_transfer} reports the mean test RMSE and standard deviation. Lower RMSE indicates better performance.

Five of the six transferred rules landed within 0.13 RMSE of the dedicated within-task DiscoMol-FTP reference, and the Lipophilicity rule on FreeSolv matched it within noise (2.20 \(\pm\) 0.16). The one clear exception is the FreeSolv rule on ESOL (0.99 \(\pm\) 0.13). Given that the reference is meta-trained on the target task while the transferred rules are not, a frozen rule thus retains most of the within-task performance at a modest cost.

\begin{table}[t]
    \centering
    \normalsize
    \setlength{\tabcolsep}{0pt}
    \renewcommand{\arraystretch}{1.08}
    \begin{tabular*}{\linewidth}{@{\extracolsep{\fill}}lccc@{}}
        \toprule
        & \multicolumn{3}{c}{Target task} \\
        \cmidrule(lr){2-4}
        Source rule & FreeSolv & ESOL & Lipophilicity \\
        \midrule
        FreeSolv-Rule
        & -- & 0.99\(\pm\)0.13 & 0.67\(\pm\)0.03 \\
        ESOL-Rule
        & 2.34\(\pm\)0.20
        & -- & 0.66\(\pm\)0.06 \\
        Lipophilicity-Rule
        & \textbf{2.20\(\pm\)0.16}
        & 0.71\(\pm\)0.02
        & -- \\
        \midrule
        DiscoMol-FTP
        & 2.21\(\pm\)0.24
        & \textbf{0.61\(\pm\)0.03}
        & \textbf{0.56\(\pm\)0.01} \\
        \bottomrule
    \end{tabular*}
    \caption{Cross-task transfer of discovered update rules on regression tasks. Lower RMSE is better.}
    \label{tab:cross_task_regression_transfer}
\end{table}

\subsection{Balanced Sampling Experiments}

In addition to the multi-view feature fusion detailed above, DiscoMol incorporates the dynamic balanced sampling strategy. For classification tasks, the data distribution of the training set is analyzed to determine the sampling protocol. In scenarios involving datasets with severe class imbalance, positive and negative sample pools are segregated, and the environment enforces a balanced sampling ratio during each state transition (step). This mechanism prevents the model from statistically converging upon the majority class and subsequently collapsing into local optima. Conversely, for datasets with relatively balanced distributions, forced balanced sampling is omitted to preserve the randomness of natural sampling. This strategy is similarly adapted for regression tasks to mitigate the under-sampling of extreme and tail samples. We present the specific sampling strategies deployed by DiscoMol across diverse tasks, alongside the corresponding experimental results, to empirically validate the efficacy and adaptability of this module (Tab.~\ref{tab:ablation_sampling_comparison}).

\begin{table}[t]
\centering
\begin{tabular}{lcccc}
\toprule
\multirow{2}{*}{\textbf{Task}} & \multicolumn{2}{c}{\textbf{Policy}} & \multicolumn{2}{c}{\textbf{ROC-AUC ($\uparrow$)}} \\
\cmidrule(lr){2-3}\cmidrule(lr){4-5}
& \shortstack{Natural\\Random} & \shortstack{Balanced\\Sampling} & \shortstack{Natural\\Random} & \shortstack{Balanced\\Sampling} \\
\midrule
BBBP     & $\times$ & \checkmark & 68.6 & \textbf{76.5} \\
HIV      & $\times$ & \checkmark & 77.0 & \textbf{78.9} \\
ClinTox  & $\times$ & \checkmark & 91.8 & \textbf{92.2} \\
BACE     & \checkmark & $\times$  & \textbf{84.3} & 83.4 \\
\bottomrule
\end{tabular}
\caption{Ablation of sampling strategies across classification benchmarks. The "Policy" column indicates the strategy automatically selected by DiscoMol. The results demonstrate that DiscoMol can activate the optimal protocol based on the specific class distribution of each dataset.}
\label{tab:ablation_sampling_comparison}
\end{table}

\subsection{Dynamic K-Fold and Deep Ensemble Experiments}

For highly data-scarce molecular property prediction (MPP) tasks (e.g., FreeSolv), single-learner predictions frequently exhibit instability. To address this, DiscoMol integrates dynamic K-Fold partitioning with a Deep Ensemble strategy \cite{DeepEnsembles}. To precisely evaluate the contributions of this strategy to the framework, we designed the following ablation studies. Within each experimental set, we present a comparative analysis between the implementation of K-Fold cross-validation and the default dataset split. For comparison, we also report the average performance of five learners (MLP) initialized with distinct random seeds (Tab.~\ref{tab:ablation_ensemble_full_comparison}).
The K-Fold mechanism maximizes the utilization of limited data by enabling distinct learners to perform the fast adaptation on discrete data subsets, simultaneously providing a validation environment for the early stopping strategy. The deep ensemble method aggregates the predictive outcomes of multiple learners to mitigate the variance inherent to singular models, thereby improving testing stability and accuracy.

\begin{itemize}
\item \textbf{Full-Ensemble Method:} Averaging the predictive outcomes of all learners during the inference stage.
\item \textbf{Validation-Selected Ensemble:} Upon completion of the fast training loop, learners are strictly ranked based on their error metrics evaluated on their respective independent validation sets.
Only the top $K$ performing learners are selected to participate in the final predictive averaging.
\end{itemize}

\begin{table}[t]
\centering
\begin{tabular}{@{}l@{\hspace{3pt}}c@{\hspace{6pt}}cccc@{}}
\toprule
\multirow{2}{*}{\textbf{Strategy}} &
\multirow{2}{*}{\textbf{K-Fold}} &
\multicolumn{4}{c}{\textbf{ROC-AUC ($\uparrow$)}} \\
\cmidrule(lr){3-6}
& & BBBP & BACE & ClinTox & HIV \\
\midrule
\multirow{2}{*}{Simple Avg.}
& $\times$   & 73.7 & 82.6 & 88.8 & 75.1 \\
& \checkmark & 75.8 & 83.0 & 90.9 & 76.2 \\
\midrule
\multirow{2}{*}{Full-Ensemble}
& $\times$   & 74.0 & 83.4 & 89.9 & 77.2 \\
& \checkmark & 76.0 & 83.8 & 91.3 & 77.7 \\
\midrule
\multirow{2}{*}{Val-Selected}
& $\times$   & 74.4 & 82.7 & 88.6 & 78.4 \\
& \checkmark & \textbf{76.5} & \textbf{84.3}
& \textbf{92.2} & \textbf{78.9} \\
\bottomrule
\end{tabular}
\caption{Ablation of Deep Ensemble strategies and K-Fold partitioning on classification benchmarks.
}
\label{tab:ablation_ensemble_full_comparison}
\end{table}

\section{Additional Analysis}

To examine which fused-feature dimensions influence the learner's predictions, we conducted gradient-based saliency analyses. These analyses characterize model sensitivity. By calculating the absolute partial derivatives of the predicted logits with respect to the fused feature vector, we analyze the learner's decision-making process at both macroscopic and microscopic levels.

\begin{figure}[t]
    \centering
    \includegraphics[width=\linewidth]{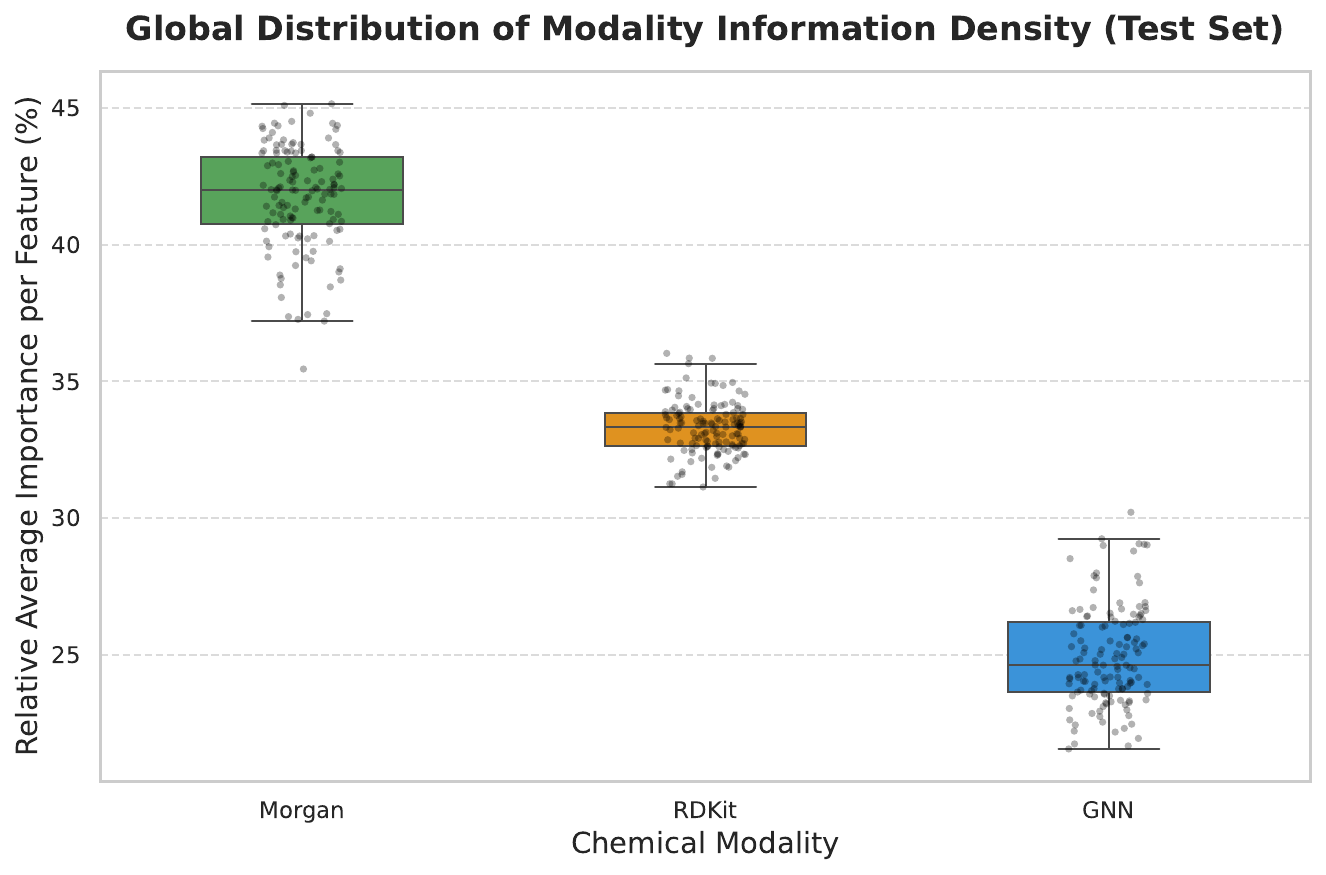} 
    \caption{Global Distribution of Modality Information Density in the BBBP Task. The learner dynamically prioritizes these highly specific topological hashes (Morgan) while utilizing dense physical priors (RDKit, 33\%) as secondary macroscopic thresholds.}
    \label{fig:global_modality_distribution_BBBP}
\end{figure}

\subsection{Multimodal Information Distribution}

In multi-modal fusion, we introduce Dimension-Normalized Saliency to measure the true information density of each modality. The global distribution of dimension-normalized saliency across the test set reveals a feature selection mechanism. In the BBBP task, Morgan fingerprints exhibit the highest median information density (41\%, Fig.~\ref{fig:global_modality_distribution_BBBP}).

\subsection{Molecular Feature and Balanced Sampling Analysis}

\begin{figure}[t]
    \centering
    \includegraphics[width=0.95\linewidth]{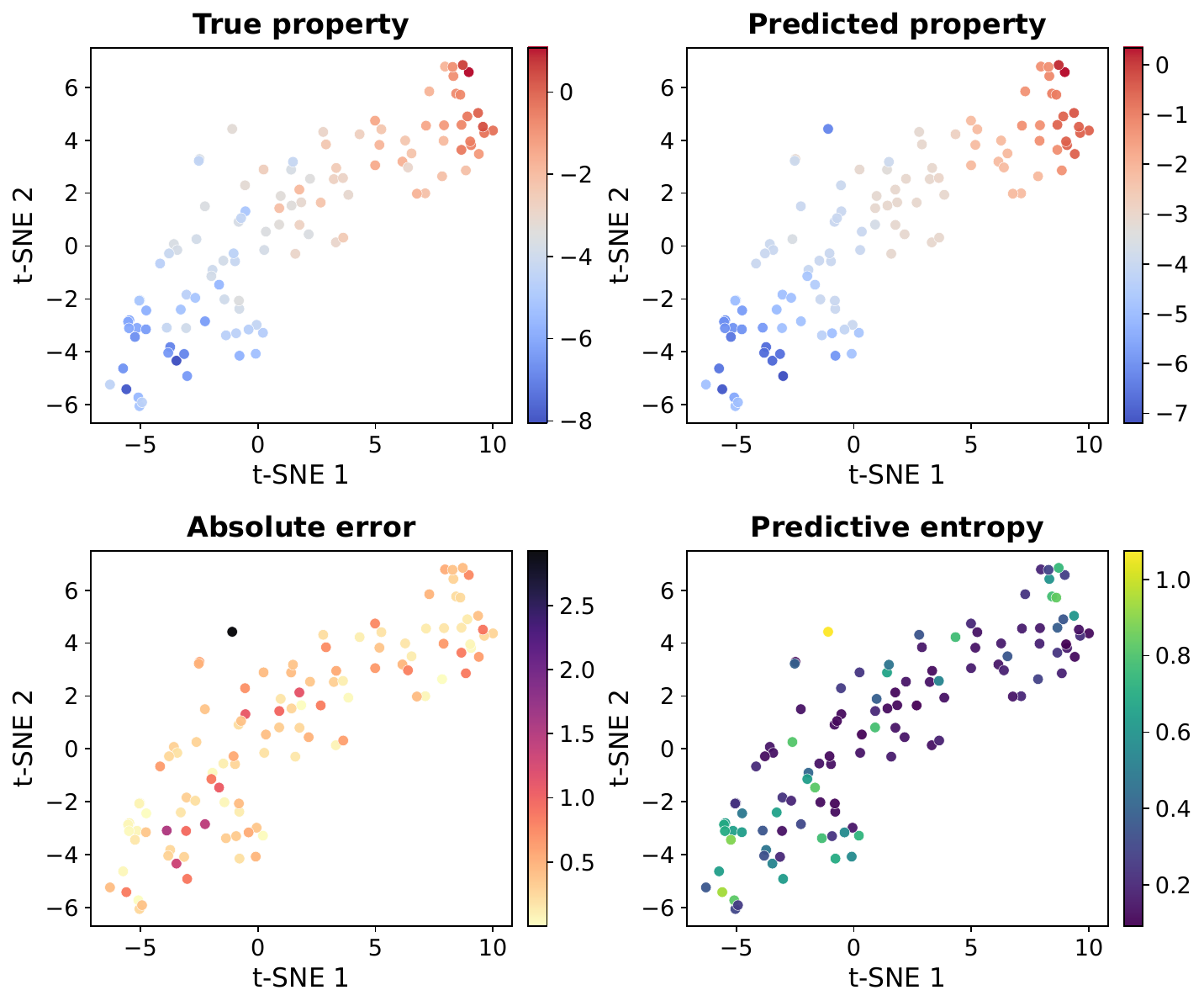} 
    \caption{ESOL representation analysis of meta-trained GIN.}
    \label{fig:esol_analysis}
\end{figure}

To further inspect whether the trained graph learner captures chemically meaningful structure-property relationships, we projected molecular representations into a two-dimensional t-SNE space and visualized the ground-truth property, predicted property, absolute error, and predictive entropy. The true-property map shows a smooth property gradient across the molecular manifold, indicating that molecules with similar graph representations tend to exhibit similar target values. The predicted-property map largely preserves this global gradient (Fig.~\ref{fig:esol_analysis}).

\begin{figure*}[t]
    \centering
    \includegraphics[width=\textwidth]{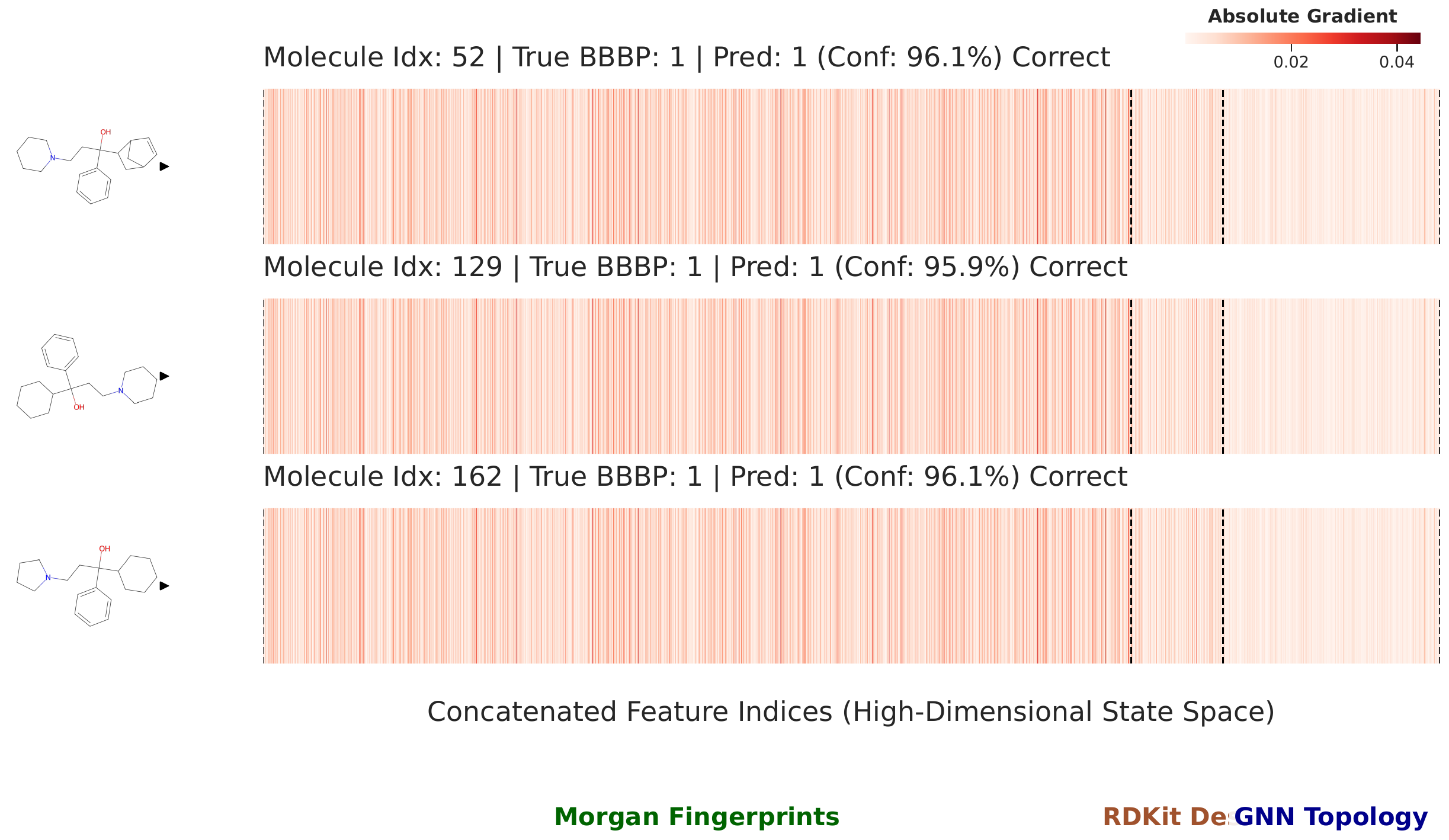}
    \caption{Saliency peaks in structurally similar molecules. The learner anchors its predictions on identical functional substructures (e.g., specific amine or aromatic rings) associated with blood--brain barrier
    permeability.}
    \label{fig:shared_saliency_spikes_BBBP}
\end{figure*}

To verify whether the learner captures consistent structural patterns at the microscopic level, we tracked several molecules with similar chemical scaffolds and the same properties in the test set. We aligned the feature saliency analysis plot of structurally similar positive molecules. Despite variations in some parts of them, the learner's attention—represented by high-intensity absolute gradients (dark red spikes)—shows recurring salient dimensions along the same vertical regions within the Morgan fingerprints (Fig.~\ref{fig:shared_saliency_spikes_BBBP}).

\begin{figure*}[t]
    \centering
    \includegraphics[width=\textwidth]{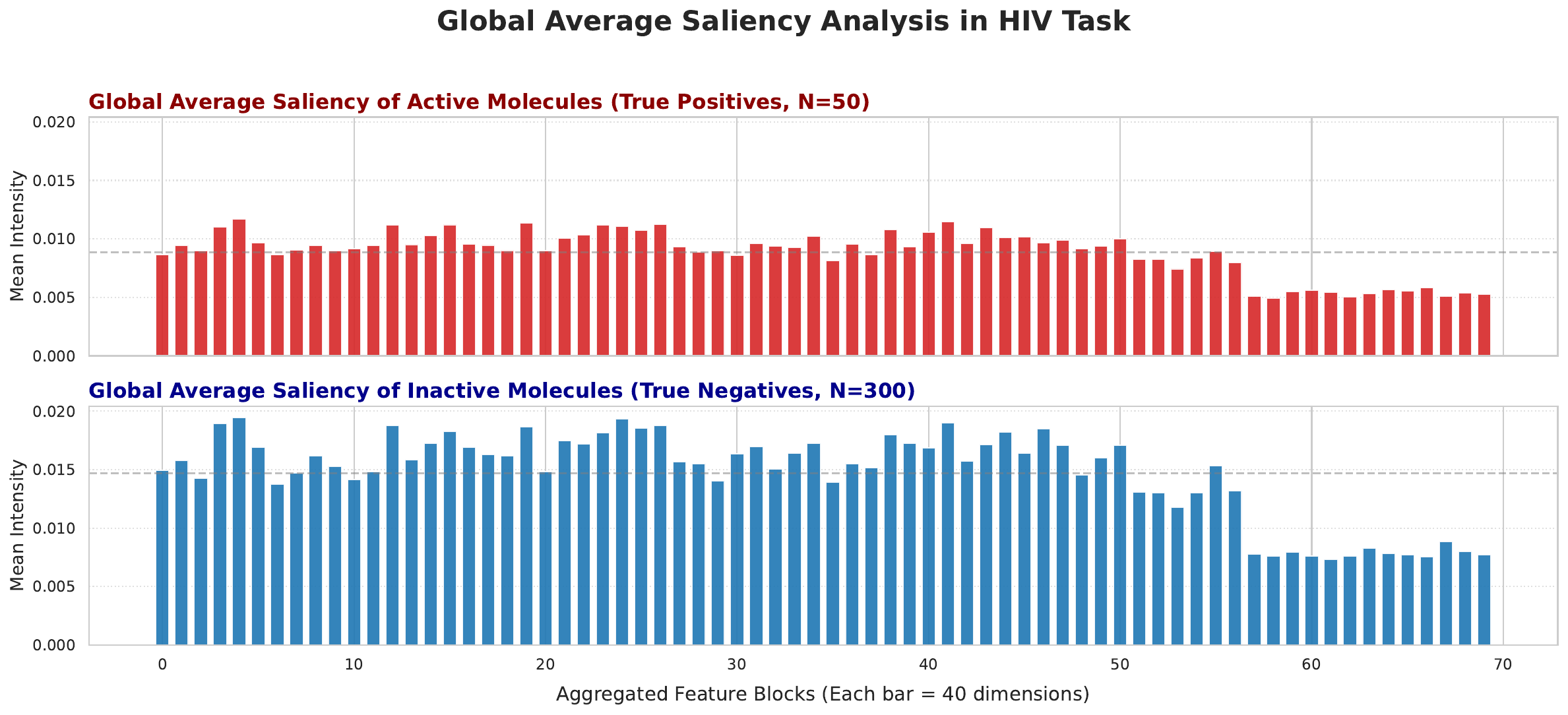}
    \caption{Global saliency analysis on HIV. Despite the severe class imbalance, the global saliency distributions differ between positive and negative samples, indicating that the learner responds differently to the minority and majority classes.}
    \label{fig:global_saliency_comparison}
\end{figure*}

Furthermore, to investigate whether DiscoMol avoids a majority-class shortcut on the highly imbalanced HIV dataset, we conducted feature saliency analyses at both the global and molecule levels. At the global level, the average saliency profiles differ between positive ($N=50$) and negative ($N=300$) samples. This class-dependent variation indicates that the learner does not rely on a uniform feature-response pattern dominated by the majority class (Fig.~\ref{fig:global_saliency_comparison}).

\begin{figure*}[t]
    \centering
    \includegraphics[width=\textwidth]{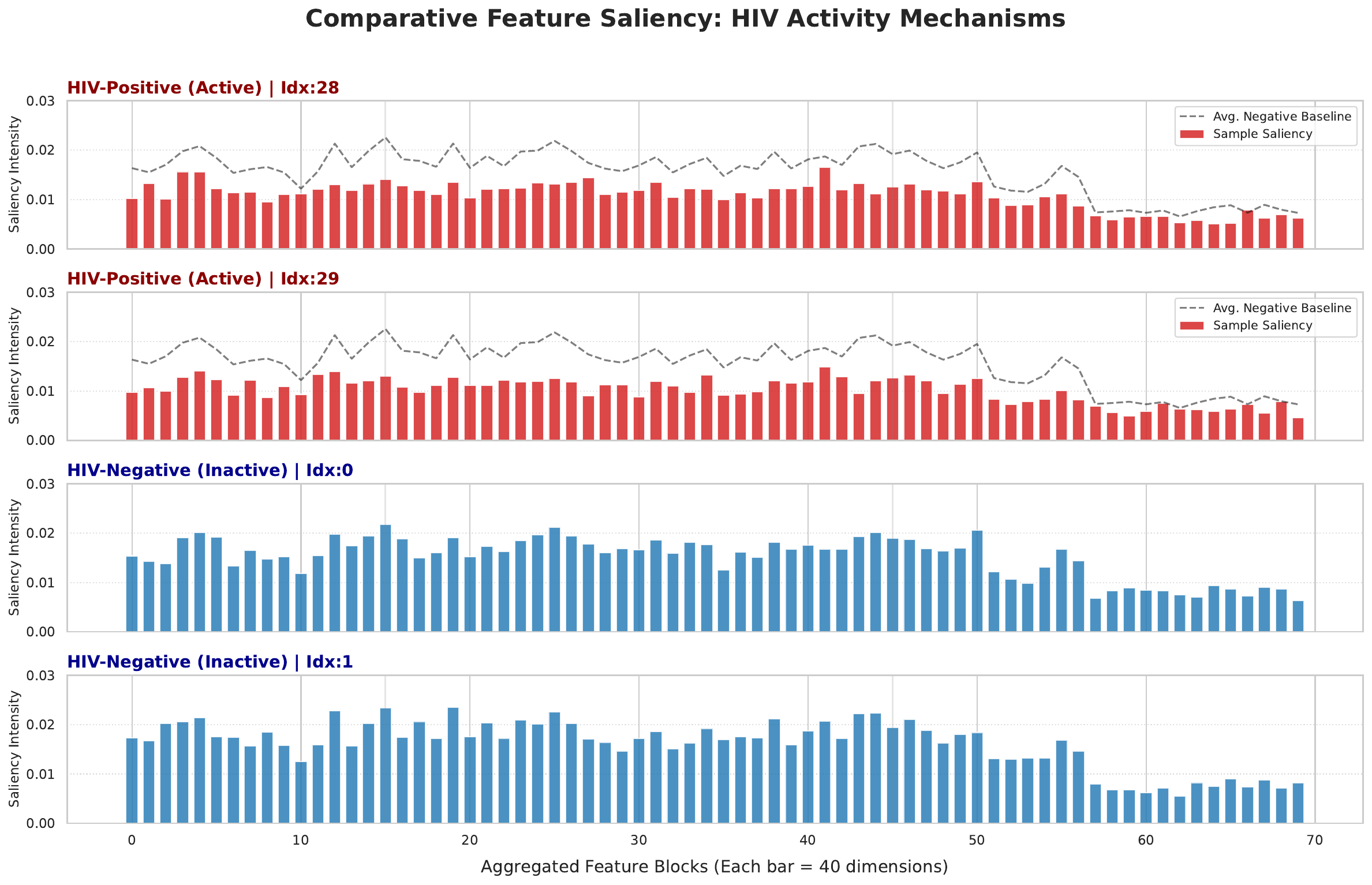}
    \caption{Saliency distributions of individual HIV molecules. The dashed line denotes the mean negative-class baseline, revealing a separation from the saliency statistics of positive samples.}
    \label{fig:hiv_saliency_aligned}
\end{figure*}

At the micro level, individual active samples (e.g., Idx: 28, 29) exhibit pronounced saliency deviations when plotted against the global average negative baseline. These specific intensity spikes indicate the model's capacity to isolate critical pharmacophoric signals from generic chemical background noise. Conversely, inactive samples (e.g., Idx: 0, 1)  lack these distinguishing peaks, further evidencing that DiscoMol achieves high predictive accuracy by dynamically recognizing topological and physicochemical feature patterns rather than exploiting statistics (Fig.~\ref{fig:hiv_saliency_aligned}).

\subsection{Feature Attribution Analysis for classification tasks}

\begin{figure*}[t]
    \centering
    \includegraphics[width=0.95\textwidth]{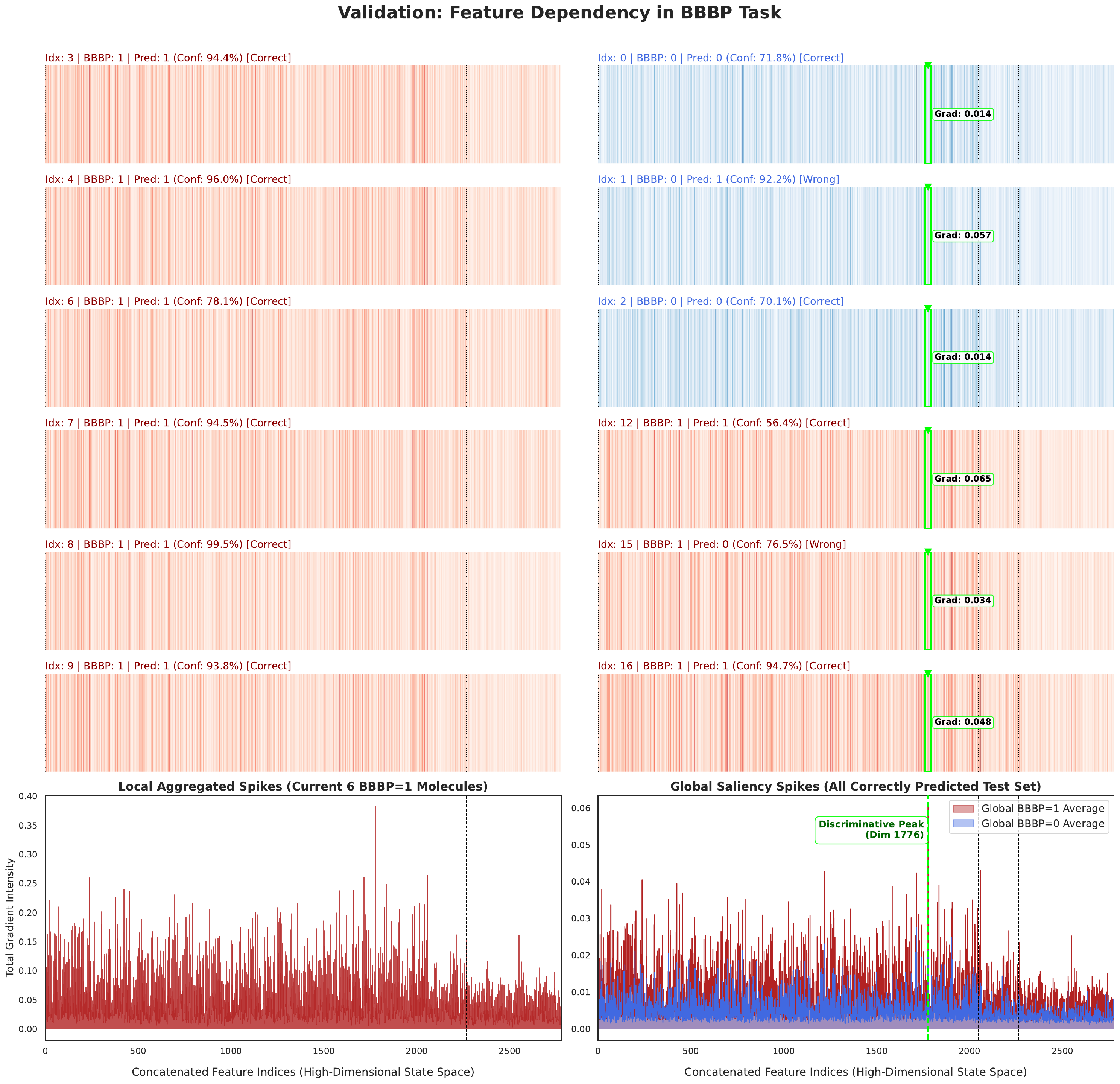} 
    \caption{Distribution of feature saliency in the BBBP task. The saliency analysis of mispredicted negative samples (e.g., Idx: 1, misclassified as positive with 92.2\% high confidence) reveals the potential limitations of meta-networks in extremely complex feature mapping.}
    \label{fig:macro_micro_comparative_saliency_BBBP}
\end{figure*}

We further investigated the divergent feature dependencies between positive and negative samples, as shown in the aggregated spike distributions (Fig.~\ref{fig:macro_micro_comparative_saliency_BBBP}). The positive samples (red region) exhibit sharp, high-intensity gradient peaks, whereas the negative samples (blue region) display a flatter and more dispersed saliency distribution. By comparing the common and differential features of the positive samples (BBBP=1) with the negative samples (BBBP=0), we found the asymmetric inference logic exhibited by the learner in the classification task.

The two-color aggregated histogram at the bottom shows that the saliency of the common feature of positive samples (red area) is significantly higher than that of negative samples (blue area) at the gradient peak (Fig.~\ref{fig:macro_micro_comparative_saliency_BBBP}). This suggests that DiscoMol is highly sensitive and focuses on the positive pharmacophores (such as specific lipophilic groups) that determine permeability when learning the BBB penetration rule. However, when identifying impenetrable negative molecules, due to the heterogeneity of negative causes, the model's attention is relatively scattered. The left column displays the saliency maps of six correctly predicted positive molecules. The right column shows the saliency maps for a mix of three negative and three positive molecules. Notably, the critical peak driving the learner's positive prediction is located at dimension 1776, with a saliency value reaching 0.06. Molecule Idx: 1 (true label = 0) exhibits a value of 0.057 at this dimension, which is close to the peak value, is associated with the misclassification as positive. Conversely, Molecule Idx: 15 is a true positive, but because its saliency at this key dimension is only 0.034, it is misclassified as negative.

\raggedbottom

\end{document}